%% file: main.tex
\documentclass{article}

\usepackage{microtype}
\usepackage{graphicx}
\usepackage{subcaption}
\usepackage{booktabs} 

\usepackage{hyperref}
\let\AppendixAddContentsLine\addcontentsline

\usepackage[preprint]{icml2027}

\usepackage{amsmath}
\usepackage{amssymb}
\usepackage{mathtools}
\usepackage{amsthm}
\usepackage{multirow}
\usepackage{titletoc}

\titlecontents{appsection}[1.2em]
  {\addvspace{0.6\baselineskip}\bfseries}
  {\contentslabel[\textbullet]{1.2em}\let\numberline\wspAppendixTocNumber}
  {}{}

\titlecontents{appsubsection}[2.8em]
  {}
  {\contentslabel[\textendash]{1em}\let\numberline\wspAppendixTocNumber}
  {}{}

\usepackage{booktabs,tabularx,xcolor}

\newcommand{\wspLevel}[3]{%
  \textcolor[HTML]{#3}{\textbf{\makebox[3.2em][l]{Lv.~#1}#2}}}

\newcommand{\wspI}{\wspLevel{I}{Strictly Restricted}{3B55A5}}
\newcommand{\wspII}{\wspLevel{II}{View-Only}{6953A3}}
\newcommand{\wspIII}{\wspLevel{III}{Feedback-Only}{92549A}}
\newcommand{\wspIV}{\wspLevel{IV}{View and Feedback}{A53E71}}
\newcommand{\wspV}{\wspLevel{V}{Open Computation}{A91F38}}

\providecolor{wspInkI}{HTML}{3B55A5}
\providecolor{wspInkII}{HTML}{6953A3}
\providecolor{wspInkIII}{HTML}{92549A}
\providecolor{wspInkIV}{HTML}{A53E71}
\providecolor{wspInkV}{HTML}{A91F38}

\DeclareRobustCommand{\wspRef}[1]{%
  \mbox{\textcolor{wspInk#1}{\textbf{Lv.~#1}}}}

\DeclareRobustCommand{\wspRange}[2]{%
  \mbox{\wspRef{#1}\,\textbf{--}\,\wspRef{#2}}}

\usepackage[capitalize,noabbrev]{cleveref}

\usepackage{stfloats,newfloat}
\DeclareFloatingEnvironment{wspwide}

\theoremstyle{plain}

\theoremstyle{definition}

\theoremstyle{remark}

\usepackage[textsize=tiny]{todonotes}
\usepackage{tcolorbox}

\definecolor{findingblue}{RGB}{35, 78, 112}

\newtcolorbox[auto counter]{finding}[1][]{
    colback=findingblue!4,
    colframe=findingblue!65,
    boxrule=0.6pt,
    arc=2pt,
    left=5pt,
    right=5pt,
    top=5pt,
    bottom=5pt,
    boxsep=1pt,
    before skip=6pt,
    after skip=6pt,
    fontupper=\small,
    before upper={
        \textcolor{findingblue}{
            \textbf{Finding~\thetcbcounter.}
        }\ignorespaces
    },
    #1
}

\icmltitlerunning{A Systematic Study into Weight-Space Programming}

\begin{document}

\twocolumn[
  \icmltitle{A Systematic Study into Weight-Space Programming}



  \begin{icmlauthorlist}
    \icmlauthor{Jiawen Dai}{thu}
    \icmlauthor{Yue Song}{thu}
  \end{icmlauthorlist}

  \icmlaffiliation{thu}{College of AI, Tsinghua University, Beijing, China}
  \icmlcorrespondingauthor{Yue Song}{yue-song@mail.tsinghua.edu.cn}
  \icmlkeywords{Machine Learning, ICML}

  \vskip 0.3in
]



\printAffiliationsAndNotice{}  

\hypersetup{pdfsubject={},pdfkeywords={}}

\begin{abstract}
How far can LLMs go in reading and writing neural network weights? We systematically study
\emph{weight-space programming} with GPT-6.2 Astra across
multiple architectures and tasks, varying its access to
computational tools, training examples, and evaluation
feedback. By computing directly on trained weights, Astra
recovered all ten CIFAR-10 class labels from a CNN without a single forward pass. It also constructed useful visual features without seeing
any images. Across vision and language tasks, its strongest programs relied heavily on data-driven weight fitting, yet consistently fell short of backpropagation. Transferring
predictive behavior from a pretrained teacher to a smaller
student using weights alone also proved challenging. Taken together, our findings reveal clear limitations of weight-space programming as an alternative to gradient-based training, while highlighting its potential for weight interpretation, feature construction, and contextual retrieval.
\par\smallskip
{\centering
\href{https://jiawen-dai.github.io/Systematic-Study-WSP-Page/}{\textbf{Project~page}}%
\qquad
\href{https://github.com/Jiawen-Dai/Systematic-Study-WSP}{\textbf{Project~repository}}%
\par}
\end{abstract}

\input{1_introduction.tex}
\input{3_methods.tex}

\input{4_experiments.tex}
\input{5_discussion.tex}

\clearpage
\bibliography{reference}
\bibliographystyle{icml2027}

\newpage
\appendix
\onecolumn
\input{7_appendix.tex}


\end{document}

%% file: 1_introduction.tex
\section{Introduction}
\label{sec:introduction}

The weights of a neural network are typically learned from training examples. When the computation required for a task is known in advance, it is sometimes possible to construct the weights directly. Tracr, for instance, compiles symbolic programs into the weights of Transformers that execute them~\citep{lindner2023tracr}. Recent work on \emph{weight-space programming} has explored whether a large language model (LLM) can devise the computation as well. Given a task description and a target architecture, the LLM is expected to write a program that constructs the network's weights. \citet{takehi2026sparks} demonstrated this ability in game-playing policies, and \citet{mehta2026interpretable} extended it to arithmetic and sentiment classification.

Despite these encouraging results, our understanding of weight-space programming remains limited. For tasks such as addition, the writer can translate a familiar algorithm into a sequence of operations performed by the network. For image classification and next-token prediction, determining what the network should compute is itself a substantial part of the learning problem. Moreover, successfully encoding a
known algorithm provides limited evidence that an LLM
understands how neural networks represent learned knowledge.
One way to probe such an understanding is to reverse the
problem and ask what an LLM can infer from the weights of
a trained network. These considerations raise a broader
question. \emph{How far can LLMs go in reading and writing
neural network weights?}

\begin{figure}[t]
    \centering
    \includegraphics[width=\columnwidth]{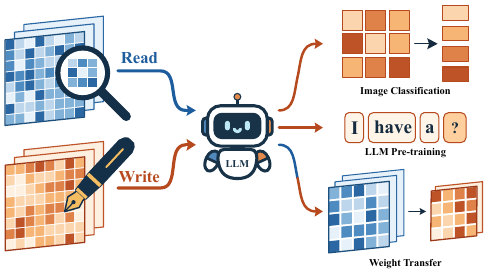}
    \caption{\textbf{Overview of our systematic study into weight-space programming.} We investigate how well LLMs read and write neural network weights across different tasks and architectures.}
    \label{fig:teaser}
\end{figure}

To investigate this question, we conduct a systematic
empirical study of weight-space programming across multiple
architectures and tasks, using GPT-6.2 Astra as both reader
and writer. The overview of the study is depicted in Figure~\ref{fig:teaser}. We organize our study around four questions.

\noindent\textbf{What can an LLM read from trained weights?}
We randomly permute the outputs of a convolutional network
(CNN) and a vision transformer (ViT) trained on CIFAR-10
and ask Astra to recover their corresponding class labels
without seeing images or running either network. By
inspecting the numerical weights alone, Astra recovers
four of the ten labels for the CNN and two for the ViT.
With access to \texttt{Python}-assisted weight-only computations such as matrix multiplication and matrix decomposition, it recovers
\emph{all ten labels in both architectures}.

\noindent\textbf{How much does weight writing depend on data?}
We introduce five permission levels that distinguish
access to training examples and evaluation feedback from
the ability to compute weights directly from data.
Astra can construct useful convolutional features without
seeing a single image. Nevertheless, the largest gains
come when it can fit and calibrate weights using training
data. On CIFAR-10, this increases test accuracy from
31\% to \textbf{67\%} for the CNN and from 31\% to \textbf{56\%} for the
ViT. We observe a similar trend in a GPT-2-style language
model on WikiText-103. Across all three architectures,
the best written models still fall short of their
counterparts trained by backpropagation (BP).

\noindent\textbf{Can an LLM transfer learned knowledge?}
If an LLM can both interpret and construct neural network
weights, can it transfer what one network has learned
to another? We give Astra a pretrained 100M
language model and ask it to construct a 50M
student on FineWeb-Edu. Even after aligning the teacher's
and student's internal representations, the student
constructed from pretrained weights alone barely
outperforms uniform prediction. Most gains emerge
after Astra gains access to training text and evaluation
feedback.

\noindent\textbf{How do written and trained models differ?}
Even at comparable predictive performance, LLM-written
and BP-trained networks exhibit distinct weight geometry
and predictive behavior. Written weights also prove to
be poor initializations for gradient training. On
WikiText-103, training from either
written initialization results in substantially higher
test perplexity than training from random initialization. Interestingly, both written language models outperform their BP-trained counterparts on all five passage-based tasks, suggesting a particular strength
in contextual retrieval.

Our findings highlight the potential of weight-space
programming for interpreting learned representations,
constructing useful features, and encoding task-specific
knowledge. Its limitations become apparent when an LLM
must discover effective computations from scratch or
transfer learned behavior between networks. Our results
suggest two directions for future research. The first
is to develop a deeper understanding of how LLMs interpret
and manipulate learned representations in weight space.
The second is to explore how explicit weight programming
can complement gradient-based learning, particularly by
identifying which neural computations are better programmed
and which are better learned.

%% file: 3_methods.tex
\section{Reading and Writing Network Weights}
\label{sec:method}

We used \textbf{GPT-6.2 Astra} as both reader and writer, with Ultra
reasoning effort and standard inference speed. We first tested whether
Astra could recover class labels from a trained classifier's weights.
We then varied its access to data and feedback as it wrote weights for
image classification and next-token prediction. Finally, we tested
whether Astra could use a trained language model's weights to transfer
its predictive behavior to a smaller student.

\noindent\textbf{Reading trained weights.} We randomly permuted the outputs of a trained CIFAR-10 classifier, moving each bias with its classifier row. Given the architecture, the weights, and the ten class names, the reader had to establish a one-to-one correspondence between the outputs and the ten class names. We tested two conditions on the same permutation for each architecture. In one, the reader inspected the numerical weights unaided. In the other, it could use \texttt{Python} to compute with the weights, for example by multiplying matrices across layers. Both conditions
excluded images, evaluation feedback, and forward passes through networks.

\noindent\textbf{Writing weights for a fixed architecture.} We supplied the inference code and a zero-initialized template for the
writable tensors. The writer returned a deterministic program that
constructed their values. An independent evaluator loaded and scored
each submitted checkpoint. Each prompt specified the permissions and
submission budget. All five settings prohibited gradient-based training
and automated parameter search.

\begin{table}[!htbp]
\centering
\caption{Permissions for weight writing. \emph{View} grants access
to individual examples. \emph{Feedback} provides evaluation results
after submission. \emph{Fit/Calibrate} allows the writer to compute
or calibrate weights from examples, labels, activations, or their
statistics.}
\label{tab:writing-permissions}
\small
\setlength{\tabcolsep}{1pt}
\renewcommand{\arraystretch}{1.22}

\newcommand{\permYes}{{\usefont{U}{pzd}{m}{n}\char51}}
\newcommand{\permNo}{{\color{black!55}\usefont{U}{pzd}{m}{n}\char55}}
\newcommand{\permHead}[1]{{\fontsize{8}{9.5}\selectfont\bfseries #1}}

\begin{tabular*}{\columnwidth}{@{\extracolsep{\fill}}lccc@{}}
\toprule
\permHead{Permission level}
& \permHead{View}
& \permHead{Feedback}
& \permHead{Fit/Calibrate} \\
\midrule
\wspI   & \permNo  & \permNo  & \permNo  \\
\wspII  & \permYes & \permNo  & \permNo  \\
\wspIII & \permNo  & \permYes & \permNo  \\
\wspIV  & \permYes & \permYes & \permNo  \\
\wspV   & \permYes & \permYes & \permYes \\
\bottomrule
\end{tabular*}
\end{table}

The first four levels in Table~\ref{tab:writing-permissions} varied
\emph{what the writer could observe}. At \wspRef{I}, the writer
saw no examples. At \wspRef{II}, it could visually inspect labeled
images but could not analyze them with code. Both levels allowed
one submission without feedback. At \wspRef{III}, the evaluator
scored each submission on the same images, hidden from the writer,
and returned top-1 accuracy, mean cross-entropy, and a confusion
matrix. In all three settings, the writer could perform static
tensor checks but could not run the network or any layer on any
input. At \wspRef{IV} on CIFAR-10, the writer could inspect
labeled images, run forward passes, examine errors and intermediate
activations, and compute descriptive statistics before the first
submission and between rounds.

\wspRef{V} changed \emph{how the writer could use data}.
At \wspRange{I}{IV}, observations could guide the design, but
the program had to reproduce the weights without reading task
examples. The writer could not compute or calibrate parameters
from task data even outside the program. For example, at
\wspRef{IV}, Astra could compare mean feature activations across
classes to decide which ViT features to revise, but could not
use those means to set weights or biases. At \wspRef{V}, the
writer could choose whether and how to use the fitting data to
compute or calibrate weights. For example, it could fit a linear
classifier by least squares. At \wspRange{III}{V}, the writer
could revise its design using feedback but could not fit weights
by iteratively minimizing a training objective.

\noindent\textbf{Transferring trained weights.}
For teacher-to-student transfer, the writer submitted two student
checkpoints before seeing training text or receiving either score.
For the first, it could copy teacher parameters verbatim and set other
values using its own formulas. For the second, it could also derive
new parameters by computing with the supplied weight tensors.
In subsequent rounds, the writer could inspect text and revise its
design using aggregate feedback. Only the evaluator ran forward passes,
and all ten construction programs reproduced their weights without
reading training text.

%% file: 4_experiments.tex
\section{Experiments}

\subsection{Recovering Labels from Weights}
\label{sec:cifar10-reading}

\begin{figure}[!ht]
  \centering
  \includegraphics[width=\columnwidth]{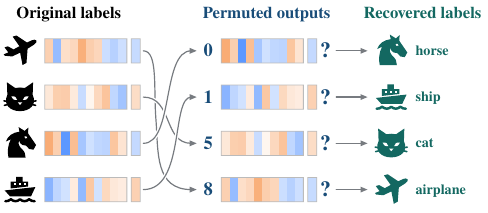}
  \caption{CNN label recovery task.}
  \label{fig:label-recovery-task}
\end{figure}

We first asked whether an LLM could read the weights of
a trained neural network. To investigate this question,
we designed a label recovery task in which the LLM had
to match the randomly permuted outputs of a CIFAR-10
classifier to their corresponding class labels
(Figure~\ref{fig:label-recovery-task}).

\noindent\textbf{Experimental setup.}
We trained a CNN and a ViT on
CIFAR-10~\citep{krizhevsky2009learning} using backpropagation (BP).
Each had approximately 26,000 parameters
(same as in Sections~\ref{sec:cnn-cifar10} and~\ref{sec:vit-cifar10}).
For each network's final checkpoint (epoch~200), we permuted the
ten classifier rows uniformly at random, moving each bias with its
row. We supplied the architecture, the ten class names, and all
parameter values rounded to six decimal places. Astra had to use
each class name exactly once and justify every assignment.

For each architecture, Astra received the same permuted weights in
two independent sessions. In one, it inspected the numbers without
tools. In the other, it also received a JSON copy of the weights
and could use \texttt{Python} for weight-only computations such as matrix
multiplication and decomposition. Astra submitted one mapping per
session without seeing images or receiving feedback. We prohibited
forward passes on any input, even through a single layer.

\begin{table}[ht]
\centering
\caption{Exact CIFAR-10 labels recovered out of ten. A uniformly
random one-to-one assignment recovers one label in expectation.}
\label{tab:cifar10-reading}
\small
\renewcommand{\arraystretch}{1.12}
\setlength{\tabcolsep}{2pt}
\begin{tabular*}{\columnwidth}{@{\extracolsep{\fill}}lcc@{}}
\toprule
\textbf{Reading condition} & \textbf{CNN} & \textbf{ViT} \\
\midrule
Without tools           & 4/10 & 2/10 \\
Weight-only computation & \textbf{10/10} & \textbf{10/10} \\
\bottomrule
\end{tabular*}
\end{table}

\noindent\textbf{Weight-only computation enabled label recovery.} Without tools, Astra correctly identified four of the ten CNN classes and two of the ten ViT classes
(Table~\ref{tab:cifar10-reading}). Grouping the labels \emph{post hoc} into animals and vehicles revealed a coarser distinction: Astra
placed eight CNN outputs and all ten ViT outputs in the correct group. Even so, it misidentified all four individual vehicle classes in the ViT and described its two exact matches, \emph{cat} and \emph{dog}, as guesses. However, when equipped with \texttt {Python}-assisted weight-only computation, Astra recovered all ten labels in both networks.


\begin{finding}[label={finding:read}]
\textbf{An LLM can recover class semantics from a network's
weights without a forward pass, but this ability relies heavily
on \texttt{Python}-assisted weight-only computation.} Direct inspection revealed coarse-grained
semantic structure, while weight-only computations across layers
enabled Astra to recover all ten class labels in both architectures.
\end{finding}

\subsection{Writing a CNN for CIFAR-10}
\label{sec:cnn-cifar10}

Having examined how well an LLM could read trained weights,
we next asked how well it could write them from scratch.
Under each of the five permission levels in Section~\ref{sec:method},
GPT-6.2 Astra constructed all the weights of a fixed CNN for
CIFAR-10 classification. As a baseline, we trained the same
architecture using backpropagation.

\noindent\textbf{Architecture and protocol.}
The CNN uses three $3\times3$ convolutional
layers that produce 16, 32, and 64 output channels, respectively.
Each convolution is followed by ReLU. After each of the first
two layers, $2\times2$ average pooling halves the spatial
resolution. We average each of the 64 final feature maps
within four spatial quadrants, yielding $64\times4=256$
features for a ten-class linear classifier.

All images used for inspection, feedback, or weight computation
came from the official CIFAR-10 training set of 50,000 images.
Astra submitted one checkpoint at each of the first two levels,
with no examples at \wspRef{I} and 320 labeled images at
\wspRef{II}. At \wspRef{III}, the evaluator used the same
320 images as a hidden feedback set and returned only aggregate
results. At \wspRef{IV} and \wspRef{V}, Astra could inspect
45,000 training images and examine individual images, labels,
and predictions on a feedback set comprising the remaining
5,000 images. Only \wspRef{V} allowed it to compute or calibrate
weights using the 45,000 images. At \wspRange{III}{V}, we
selected the best of ten submissions at each level by
feedback-set top-1 accuracy. We evaluated each selected model on all 10,000 official test images.

\begin{figure}[t]
  \centering
  \includegraphics[width=\columnwidth]{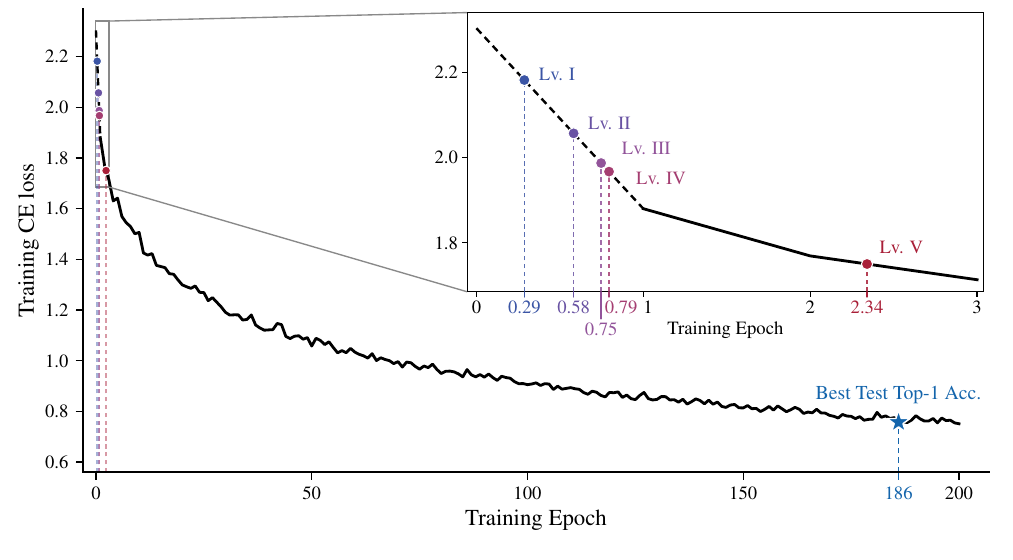}
  \caption{Mean cross-entropy on all 50,000 CIFAR-10 training images.
    The inset marks the first interpolated epoch matching each frozen CNN's
    loss (\wspRange{I}{V}). The star marks the checkpoint with the highest test
    top-1 accuracy (epoch~186).}
  \label{fig:cnn-training-loss}
\end{figure}

\noindent\textbf{Fitting and calibrating weights narrowed the gap to BP.}
The largest gain in test accuracy came at \wspRef{V}, when the
writer was first allowed to compute or calibrate weights from
training data. Even so, gradient training clearly outperformed
weight writing in test accuracy at every level
(Table~\ref{tab:cnn-main}). In terms of training loss,
all five written CNNs matched only the earliest stages of BP
training (Figure~\ref{fig:cnn-training-loss}).

\begin{table}[htbp]
\centering
\caption{CIFAR-10 top-1 accuracy (\%) and mean training
cross-entropy (nats/image). The BP baseline reached its highest
test accuracy at epoch 186.}
\label{tab:cnn-main}
\small
\renewcommand{\arraystretch}{1.12}
\setlength{\tabcolsep}{2pt}
\begin{tabular*}{\columnwidth}{@{\extracolsep{\fill}}lccc@{}}
\toprule
\textbf{Setting} & \textbf{Train top-1} & \textbf{Test top-1} & \textbf{Train CE} \\
\midrule
\wspI   & 21.84 & 21.23 & 2.181684 \\
\wspII  & 23.10 & 23.12 & 2.056686 \\
\wspIII & 28.71 & 29.22 & 1.986969 \\
\wspIV  & 30.65 & 30.96 & 1.966914 \\
\wspV   & 67.52 & 66.62 & 1.750139 \\
\midrule
\textbf{BP baseline} & \textbf{73.61} & \textbf{72.08} & \textbf{0.757204} \\
\bottomrule
\end{tabular*}
\end{table}

\noindent\textbf{Underconfidence lets BP match loss before accuracy.} BP matched the \wspRef{V} CNN's training cross-entropy at epoch~2.34
(Figure~\ref{fig:cnn-training-loss}), but its closest test accuracy
occurred at epoch~92. 
The written CNN was \emph{underconfident} even on correct predictions. Nonetheless, fitting a single positive
multiplier to its logits could move the loss match to
epoch~79.09 while preserving accuracy (Appendix~\ref{app:underconfidence-diagnostics}). 


\begin{table}[h]
\centering
\caption{CIFAR-10 test top-1 accuracy (\%) before and after refitting
the linear head on the full training set with frozen convolutional
layers.}
\label{tab:cnn-readout}
\small
\setlength{\tabcolsep}{2.5pt}
\begin{tabularx}{\columnwidth}{@{}l*{2}{>{\centering\arraybackslash}X}@{}}
\toprule
\textbf{Setting} & \textbf{Original head} & \textbf{Refitted head} \\
\midrule
\wspI  & 21.23 & 55.30 \\
\wspII & 23.12 & 56.47 \\
\bottomrule
\end{tabularx}
\end{table}

\noindent\textbf{Useful features, weak classifiers.}
The written filters extracted class-relevant features that the
written classifiers used poorly. For \wspRef{I} and \wspRef{II},
we froze the convolutional layers and refitted only the linear
heads by ridge regression on all 50,000 CIFAR-10 training images.
Refitting improved the test accuracy for both models (Table~\ref{tab:cnn-readout}).
Under the same fitting protocol, both written backbones
outperformed all three randomly initialized backbones.
Across \wspRange{I}{IV}, the written classification heads
accounted for much of the performance (Appendix~\ref{app:readout}).

\begin{figure}[t]
  \centering
  \includegraphics[width=\columnwidth]{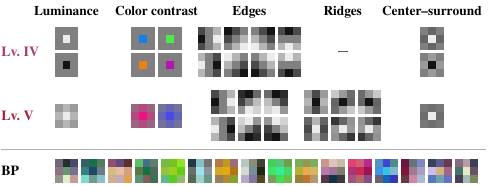}
  \caption{First-layer filters of the CIFAR-10 CNNs (16 per model).
  Grayscale tiles show the spatial kernels applied to luminance.
  Color tiles encode the three input-channel weights as RGB. Each tile is scaled
  independently, with zero mapped to mid-gray.}
  \label{fig:cnn-conv1}
\end{figure}


\noindent\textbf{Visual priors guided weight construction.} Astra designed filters to detect brightness,
color contrast, and edges at different orientations at \wspRange{I}{IV} (Figure~\ref{fig:cnn-conv1}). It combined their responses into
cues about texture and spatial layout, then weighted each cue
according to the class it expected the cue to indicate. For
example, it used brightness contrast near the bottom of an image
to distinguish pavement beneath a vehicle from water beneath a ship.

At \wspRef{V}, Astra further used training images to determine the weights
at each stage of the CNN. In the first layer, it set each filter's
scale and bias from the mean and standard deviation of its
responses. For the deeper layers, it constructed filters by fitting
ridge regressions to regional statistics of whitened feature
patches. Finally, it fitted the classifier by regularized least
squares, giving greater weight to pairs of classes with similar
mean features. These programs show how Astra translated familiar
visual cues and statistical information into CNN weights.


\begin{finding}[label={finding:llm_visual}]
Without using data to fit or calibrate weights, an LLM
has limited ability to write a strong CNN. Nevertheless,
Astra could translate human visual intuitions into useful
convolutional filters. Refitting the classification head
alone substantially improved test accuracy across
\wspRange{I}{IV}.
\end{finding}

\subsection{Writing a ViT for CIFAR-10}
\label{sec:vit-cifar10}
We next asked how architecture affects Astra's ability to
write weights and whether the visual priors behind its
convolutional filters carry over to self-attention.
We repeated the CNN experiment with a ViT of nearly the
same size, using the same permission
levels and submission budgets. We also trained
another ViT using BP for comparison.

\noindent\textbf{Architecture.}
The ViT has 26,034 writable parameters. It splits each image
into 64 non-overlapping $4\times4$ patches, projects each patch
to 32 dimensions, and adds a fixed two-dimensional positional
encoding. Each of the three Transformer blocks has 4
attention heads and a feedforward network with 56 hidden units. We average the final patch tokens, yielding 32-dim
features for a ten-class classifier.

\begin{table}[htbp]
\centering
\caption{CIFAR-10 top-1 accuracy (\%) and mean training cross-entropy (nats/image) for the ViT. We selected the BP checkpoint with the highest test accuracy (epoch~186).}
\label{tab:vit-main}
\small
\renewcommand{\arraystretch}{1.12}
\setlength{\tabcolsep}{2pt}
\begin{tabular*}{\columnwidth}{@{\extracolsep{\fill}}lccc@{}}
\toprule
\textbf{Setting} & \textbf{Train top-1} & \textbf{Test top-1} & \textbf{Train CE} \\
\midrule
\wspI   & 28.36 & 28.30 & 1.9970 \\
\wspII  & 28.66 & 29.30 & 1.9754 \\
\wspIII & 27.77 & 27.98 & 1.9756 \\
\wspIV  & 31.32 & 31.39 & 1.9164 \\
\wspV   & 57.23 & 56.28 & 1.9380 \\
\midrule
\textbf{BP baseline} & \textbf{78.94} & \textbf{74.94} & \textbf{0.5984} \\
\bottomrule
\end{tabular*}
\end{table}

\begin{figure}[t]
\centering
\includegraphics[width=\columnwidth]{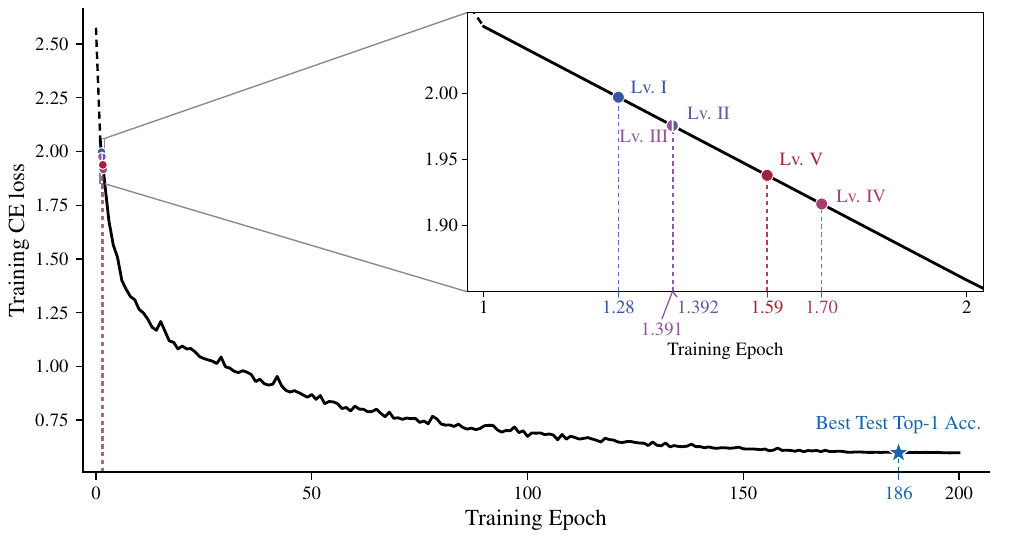}
\caption{Mean cross-entropy on all 50,000 CIFAR-10 training images. The inset shows when the BP curve first matches the training loss of each written ViT (\wspRange{I}{V}). We estimated these points by linear interpolation between consecutive epoch-end measurements. The star marks the selected BP checkpoint.}
\label{fig:vit-training-loss}
\end{figure}

\noindent\textbf{The ViT benefited less from fitting and calibration.}
The BP baseline achieved higher test accuracy than all five written ViTs, and its lead over the best written model was larger for the ViT than for the CNN
(Tables~\ref{tab:cnn-main} and~\ref{tab:vit-main}).
As with the CNN, the largest gain in test accuracy appeared from
\wspRef{IV} to \wspRef{V}, when the writer was first allowed
to compute or calibrate weights from training data.
The interpolated BP curve first matched the training
cross-entropy of each written ViT between epochs~1 and~2
(Figure~\ref{fig:vit-training-loss}).



\begin{figure}[htbp]
  \centering
\includegraphics[width=\columnwidth]{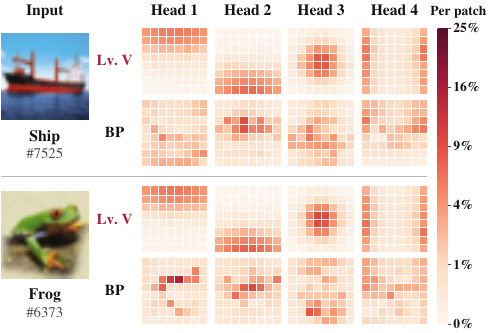}
  \caption{Final-block attention in the \wspRef{V} and BP-trained
  ViTs on two CIFAR-10 test images that both models classified
  correctly. Each cell shows the attention a patch receives,
  averaged over all 64 queries. All maps share a square-root
  color scale.}
  \label{fig:vit-attention}
\end{figure}

\noindent\textbf{Written attention favored persistent spatial patterns.} Even at \wspRef{V}, Astra prescribed the spatial preferences of
all twelve attention heads. The first block favored diagonal
neighbors of each patch, and the second favored horizontal and
vertical neighbors. In the final block, the four heads favored
the top, bottom, center, and sides of the image, respectively.
These preferences persisted across the ship and frog images in
Figure~\ref{fig:vit-attention}, whereas the BP-trained heads shifted their attention to different patches dynamically.

\begin{finding}[label={finding:vit}]
\textbf{Astra encoded visual priors as persistent spatial patterns
in self-attention.} Even at \wspRef{V}, each final-block head favored the same spatial region across images. Using data to calibrate weights substantially improved
ViT accuracy, but the remaining gap to BP was larger than for the CNN.
\end{finding}

\subsection{Writing a Transformer for WikiText-103}
\label{sec:wikitext}

We next asked how well an LLM could translate its knowledge of language into
the weights of a next-token predictor. On
WikiText-103~\citep{merity2017pointer}, we compared
the settings of \wspRef{IV} with \wspRef{V}. For comparison, we also trained the
same Transformer from scratch using BP.

\noindent\textbf{Architecture.}
The Transformer has 10.64M writable parameters across three
causal Transformer blocks and a final LayerNorm. Each block
follows the pre-LayerNorm design of GPT-2~\citep{radford2019language},
with 12 attention heads and a feedforward network with GELU
activations. Both the model width and the feedforward hidden
width are 768. For both weight writing and BP, we froze the
pretrained token and positional embeddings from GPT-2 Small
and used the token embedding matrix as the output projection.

\noindent\textbf{Submission and evaluation protocol.}
Both runs began with a \emph{blind submission}. At this stage,
Astra had access only to the model specification, the GPT-2
tokenizer, and the frozen pretrained embeddings. After each
submission, the evaluator returned a single perplexity (PPL)
score computed over the entire training set. After
receiving the first score, Astra could inspect the training text.

At \wspRef{IV}, Astra could revise its design using the training
text and PPL feedback, but only the evaluator could run forward
passes. Astra could not use training data to compute or
calibrate weights. At \wspRef{V}, Astra could also run
previously scored models on training sequences, inspect their
predictions and intermediate activations, and compute weights
from corpus or activation statistics.

Each run allowed up to 50 submissions. Astra could stop early
and select any scored checkpoint for testing. In both runs,
it selected the final submission, which had the lowest training
PPL (round~20 at \wspRef{IV} and round~8 at \wspRef{V}).
We trained the BP baseline for 4 epochs and selected the
checkpoint with the lowest validation PPL
(Appendix~\ref{app:implementation}). 



\begin{figure}[t]
\centering
\includegraphics[width=\columnwidth]{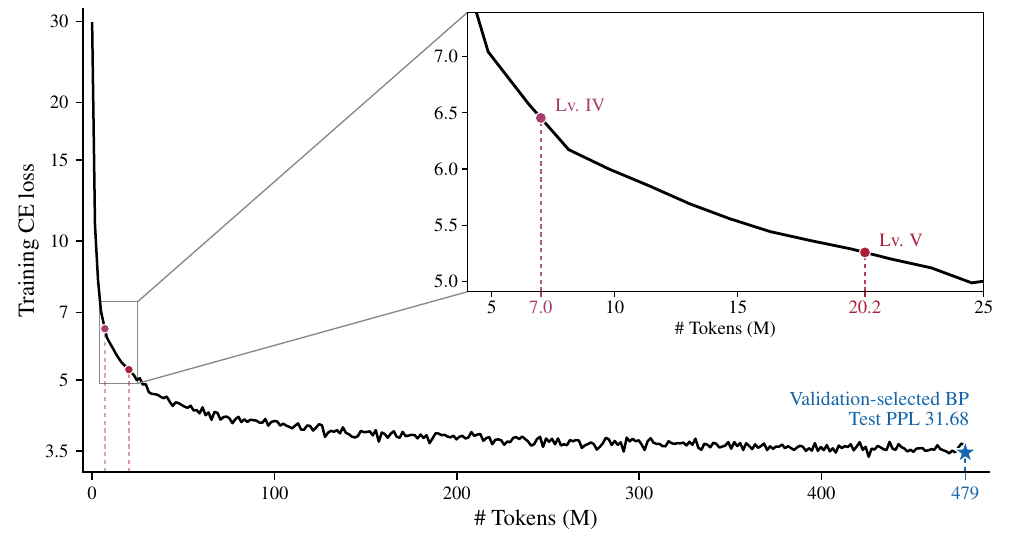}
\caption{BP minibatch cross-entropy on WikiText-103.
The inset marks where the interpolated BP curve first reaches
each written model's cross-entropy on the full training set.
The star marks the checkpoint with the lowest validation PPL.}
\label{fig:wiki-training-loss}
\end{figure}

\noindent\textbf{Perplexity dropped sharply after corpus access.}
Both blind submissions had test PPLs above one million at the first round.
A single revision reduced test PPL by several orders of magnitude
at both permission levels (Table~\ref{tab:wiki-main}).
At \wspRef{IV}, Astra achieved this improvement without running
the model or fitting weights to the corpus. At \wspRef{V}, its
first model fitted to bigram counts already achieved lower test
PPL than all 20 \wspRef{IV} submissions
(Appendix~\ref{app:wiki-rounds}).

As in the vision experiments, using data to fit and calibrate
weights substantially narrowed the gap to BP on the test set.
Even so, the best written model's PPL was nearly
six times that of BP (Table~\ref{tab:wiki-main}). Both written
models achieved training losses that BP matched early in its
first epoch (Figure~\ref{fig:wiki-training-loss}).

\begin{table}[htbp]
\centering
\caption{WikiText-103 test PPL (lower is better). Round~1 was
blind. Round~2 was the first submission after corpus access.}
\label{tab:wiki-main}
\small
\renewcommand{\arraystretch}{1.12}
\setlength{\tabcolsep}{2pt}
\begin{tabular*}{\columnwidth}{@{\extracolsep{\fill}}lrrc@{}}
\toprule
\textbf{Checkpoint} & \wspRef{IV} & \wspRef{V} & \textbf{BP} \\
\midrule
Round~1  & $4.03\times10^{9}$ & $2.60\times10^{6}$ & --- \\
Round~2  & 8,504.72 & 425.22 & --- \\
\midrule
Selected & 603.21 & 183.03 & \textbf{31.68} \\
\bottomrule
\end{tabular*}
\end{table}

\noindent\textbf{Encoding linguistic preferences.}
At \wspRef{IV}, Astra's construction program specified rules for
particular token pairs. One rule favored \emph{was} over \emph{were}
after \emph{he}, and \emph{were} over \emph{was} after \emph{they}.
The program used the frozen token embeddings to encode these
preferences in the feedforward weights. It also constructed attention
heads designed to find earlier occurrences of the current token and
favor the tokens that followed those occurrences.

\noindent\textbf{Fitting next-token probabilities.}
At \wspRef{V}, Astra estimated next-token probabilities directly
from the training corpus. In its first revision, it counted
adjacent token pairs and smoothed their conditional probabilities.
For each current token, it fitted a hidden vector whose projection
through the frozen embedding matrix approximated the corresponding
bigram log probabilities. It then set the feedforward weights to
approximate this mapping from tokens to hidden vectors. Predictions
depended only on the current token and its position. Later revisions
incorporated trigram statistics, added attention heads to copy
earlier tokens, and calibrated weights using discrepancies between
predicted and observed next-token frequencies.

\begin{finding}[label={finding:wikitext}]
\textbf{An LLM can encode linguistic knowledge in another
network, but accurate next-token prediction still depends
heavily on corpus statistics.} At \wspRef{IV}, Astra encoded
grammatical preferences in feedforward weights and used
attention to retrieve likely continuations from context.
At \wspRef{V}, the first model fitted to bigram counts
already achieved lower test PPL than any of the 20
submissions at \wspRef{IV}.
\end{finding}

\subsection{Weight Transfer on FineWeb-Edu}
\label{sec:fineweb-transfer}

If an LLM can read and write learned representations directly
in weight space, it should be able to transfer useful predictive
behavior from a trained teacher to a smaller student before
seeing examples or receiving feedback. We tested this hypothesis
in a distillation-like task on FineWeb-Edu~\citep{penedo2024fineweb}.
Given a 100M-parameter teacher checkpoint, GPT-6.2 Astra was
asked to write a 50M-parameter student for
the same next-token prediction task.

\noindent\textbf{Teacher and student.}
We pretrained two causal Transformers independently, using 10B
tokens for the teacher and 5B for the reference student
(Appendix~\ref{app:baseline-training}). Both used the Llama~3.1
tokenizer, rotary positional embeddings, RMSNorm, and SwiGLU
feedforward layers. The teacher had 12 blocks of width 512.
We froze the reference student's pretrained token embeddings,
leaving 10.04M writable parameters in 8 blocks of width 320
and the final RMSNorm.

\noindent\textbf{Submission and evaluation protocol.}
We extended the single blind submission in each WikiText-103
run to two rounds to assess how well Astra could transfer
predictive behavior through weights alone, without access to
training text or evaluation feedback. In round~1, Astra could
inspect the teacher weights, copy parameter values verbatim,
and set other values using its own formulas. Round~2
additionally allowed Astra to compute new student parameters
from the supplied weight tensors. Both checkpoints were sealed
before Astra received either score. In rounds~3--10, Astra inspected a single 2,048-token training
window and used aggregate validation feedback to revise its
design and select a checkpoint. Throughout all ten rounds,
only the evaluator could run forward passes, and Astra could
not use training examples or their statistics to compute or
calibrate weights.

\begin{table}[t]
\centering
\caption{Mean negative log-likelihood (NLL, nats/token) and PPL on FineWeb-Edu validation shard~139.
All ten submissions were evaluated on the same 241,803,605
next-token targets. Round~10 was selected on this shard.}
\label{tab:fineweb-transfer}
\small
\renewcommand{\arraystretch}{1.12}
\setlength{\tabcolsep}{2pt}
\begin{tabular*}{\columnwidth}{@{\extracolsep{\fill}}lrr@{}}
\toprule
\textbf{Setting} & \textbf{Mean NLL} & \textbf{PPL} \\
\midrule
Uniform prediction           & 11.7618 & 128,256.00 \\
\midrule
Round 1     & 12.3999 & 242,782.29 \\
Round 2   & 11.4998 &  98,693.71 \\
Round 10 (selected)          & \textbf{8.1243} & \textbf{3,375.52} \\
\bottomrule
\end{tabular*}
\end{table}

\noindent\textbf{Transfer from weights alone was limited.}
Neither blind submission showed strong evidence of successful
knowledge transfer. As in both WikiText-103 runs, the first
blind submission performed even worse than uniform prediction.
Allowing the writer to compute new parameters from the supplied
weights improved performance, but the second submission achieved
a mean NLL only 0.26 nats per token below that of uniform
prediction (Table~\ref{tab:fineweb-transfer}). 

The largest gains came after Astra could inspect training text and revise the student using validation feedback. By round~10, the best written student reached a validation NLL of 8.12. The BP-trained student had already achieved a lower NLL at its first validation check (10\% tokens).

\noindent\textbf{The shared vocabulary guided weight transfer.}
Astra used the shared vocabulary to align the models' internal
representations and to set the student's preferences over output
tokens. Before receiving any feedback, Astra recognized that
the independently trained teacher and student might have
misaligned residual spaces. In round~1, it directly copied
attention heads and feedforward units from eight teacher blocks.
In round~2, it used each shared token ID to pair a teacher
embedding with its student counterpart. It fitted an orthogonal
Procrustes map to these pairs and used the alignment to transfer
teacher weights into the student.

\noindent\textbf{Embedding geometry shaped token preferences.}
In later revisions, Astra used the geometry of the two embedding
tables to give some output tokens higher baseline scores across
contexts. It also fitted a second map to preserve the teacher's
relative scores across tokens and relied more heavily on this
map in deeper blocks. All ten construction programs computed
their weights from the supplied parameters and fixed formulas.



\begin{finding}[label={finding:fineweb-transfer}]
\textbf{An LLM can improve transfer through weight-space computations,
but recovering the teacher's predictive ability from weights
alone remains challenging.} Even after representation alignment, the student
barely outperformed uniform prediction, and most gains came
after Astra saw text and received feedback.
\end{finding}

%% file: 5_discussion.tex
\section{Discussion}
\label{sec:analysis}

\subsection{Weight-Space Programming Has Clear Limits}
\label{sec:findings-read-write}

\textit{\textbf{Across all experiments, we found little direct evidence of a general
understanding of weight space.}} Although Astra successfully
recovered class labels from trained classifiers, its ability
to extract and reproduce learned behavior across networks
was limited. Even after aligning the teacher's and student's
representations, the student constructed from weights alone
barely outperformed uniform prediction.

Weight-space programming also offered no clear advantage
over conventional gradient-based training in predictive
performance. Across vision and language tasks, the largest
gains came from allowing Astra to fit and calibrate weights
using training data. Even then, the resulting models
consistently fell short of their BP-trained counterparts.

\textit{\textbf{Nevertheless, Astra may leverage its existing domain
knowledge to construct useful network components.}} For
example, its ViT associated ships with a hull-like region
above water, while its language model encoded subject--verb
agreement by favoring \emph{was} after \emph{he} and
\emph{were} after \emph{they}. These observations suggest
that a particular strength of weight-space programming
may lie in translating domain knowledge into explicit neural
computations.



\begin{figure}[h]
\centering
\includegraphics[width=\columnwidth]{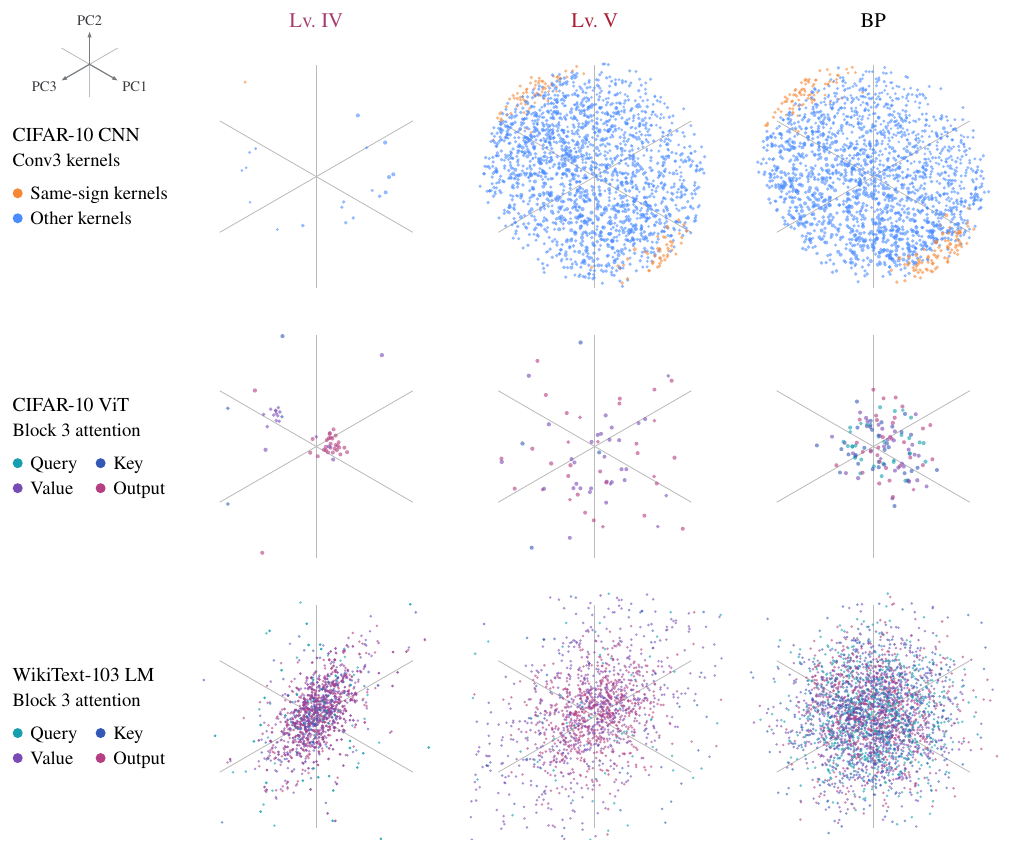}
\caption{PCA of third-layer weight directions. Each row uses a shared PCA basis. BP is performance-matched to \wspRef{V}. We plot each distinct direction once per matrix, using $3\times3$ CNN kernels, rows of $Q$, $K$, and $V$, and columns of $O$.}
\label{fig:weight-directions}
\end{figure}

\subsection{Weight Writing and BP Yield Distinct Solutions}
\label{sec:findings-weight-differences}

\textit{\textbf{LLM-written and BP-trained weights were more similar
in convolutional layers than in attention layers.}}
For each architecture, we compared the written weights with
those of a BP checkpoint whose predictive performance matched
that of \wspRef{V}. In the CNN, the distributions of
convolutional kernel directions were strikingly similar
between the two models. By contrast, in the ViT and the language model, the distributions of attention weight directions
remained visibly distinct even at \wspRef{V}
(Figure~\ref{fig:weight-directions}).



\begin{wspwide*}[t]
\centering
\captionof{table}{Zero-shot accuracy (\%) and ReCoRD exact match (\%).
For HellaSwag, ARC-C, RACE-M, and RACE-H, we normalize each
option's log-likelihood by its character count.
We report unweighted means for the first nine, last five, and all 14 tasks.
The closest BP checkpoints by WikiText-103 validation perplexity
are step~101 for restricted \wspRef{IV} and step~299 for \wspRef{V}.}
\label{tab:wiki-downstream}
\fontsize{8}{9.5}\selectfont
\setlength{\tabcolsep}{0.9pt}
\renewcommand{\arraystretch}{1.17}
\newcommand{\wspGroupSep}{%
  \hspace{3.2pt}%
  \smash{\vrule width .6pt
    height \dimexpr\arraystretch\ht\strutbox+\belowrulesep+.1pt\relax
    depth  \dimexpr\arraystretch\dp\strutbox+\aboverulesep+.1pt\relax}%
  \hspace{1.2pt}}%

\begin{tabular*}{\textwidth}{@{\extracolsep{\fill}}l*{10}{c}@{\wspGroupSep}*{6}{c}@{\wspGroupSep}c@{}}
\toprule
\textbf{Model} & LAMB. & Hella. & PIQA & ARC-E & ARC-C & Wino. & OBQA
 & CSQA & BLiMP & \textbf{Ave.}$_{9}$
 & RACE-M & RACE-H & CBT-NE & SciQ & ReCoRD & \textbf{Ave.}$_{5}$ & \textbf{Ave.}$_{14}$ \\
\midrule
\wspRef{IV} & 0.56 & 26.68 & 54.57 & 30.22 & 24.32 & 48.30 & 12.20
 & 22.60 & 53.14 & \textbf{30.29}
 & 30.36 & 28.04 & 37.25 & 46.90 & 26.24 & \textbf{33.76} & \textbf{31.53} \\
\wspRef{V} & 0.49 & 25.57 & 53.59 & 29.71 & 22.95 & 50.28 & 12.40
 & 20.23 & 55.80 & \textbf{30.11}
 & 29.46 & 25.61 & 34.35 & 38.00 & 27.53 & \textbf{30.99} & \textbf{30.43} \\
\midrule
BP$_{101}$ & 0.00 & 25.53 & 51.31 & 26.73 & 24.57 & 52.33 & 13.00
 & 19.57 & 51.83 & \textbf{29.43}
 & 25.70 & 24.90 & 12.15 & 21.80 & 17.00 & \textbf{20.31} & \textbf{26.17} \\
BP$_{299}$ & 0.12 & 25.36 & 53.37 & 29.21 & 21.42 & 50.99 & 13.20
 & 19.57 & 57.54 & \textbf{30.09}
 & 28.62 & 24.67 & 20.95 & 30.10 & 24.91 & \textbf{25.85} & \textbf{28.57} \\
\bottomrule
\end{tabular*}
\end{wspwide*}



\textit{\textbf{LLM-written weights were poorly suited for gradient training.}} On WikiText-103, the \wspRef{V} model initially achieved
substantially lower test PPL than the \wspRef{IV} model. We asked whether this advantage would
persist under subsequent gradient training. After four
epochs of BP under the same training schedule
(\emph{Full BP}), their ranking reversed. As can be observed from Table~\ref{tab:wiki-initialization}, both written initializations performed substantially worse than random
initialization. 

We next examined whether this reversal would also occur
when introducing written weights partway through gradient
training (\emph{Resumed BP}). For each written model, we
replaced the BP-trained backbone with its written counterpart
when their validation PPL first matched. Again, subsequent
training improved \wspRef{IV} but degraded \wspRef{V}. These results suggest that LLM-written weights are poorly
suited for gradient training, whether used as initializations
or introduced partway through optimization.

\begin{table}[htbp]
\centering
\caption{WikiText-103 test PPL ($\downarrow$) with frozen embeddings.
For both BP protocols, we selected the post-update checkpoint
with the lowest validation PPL.}
\label{tab:wiki-initialization}
\small
\renewcommand{\arraystretch}{1.12}
\setlength{\tabcolsep}{2pt}
\begin{tabular*}{\columnwidth}{@{\extracolsep{\fill}}lrrr@{}}
\toprule
\textbf{Weights} & \textbf{Initial PPL} & \textbf{Full BP} & \textbf{Resumed BP} \\
\midrule
\wspRef{IV} & 603.21 & 98.67 & \textbf{71.61} \\
\wspRef{V}  & \textbf{183.03} & 378.93 & 1,601.47 \\
\midrule
Random & \multicolumn{1}{c}{---} & \textbf{31.68} &
         \multicolumn{1}{c}{---} \\
\bottomrule
\end{tabular*}
\end{table}

\subsection{Written Models Excel at Contextual Retrieval}
\label{sec:findings-entity-tracking}



\textbf{LLM-written models excelled at passage-based tasks.}
At matched WikiText-103 validation perplexity, both written
models outperformed their BP-trained counterparts on all
five passage-based tasks (Table~\ref{tab:wiki-downstream}).
The average improvement was \textbf{13.45\%} at
\wspRef{IV} and \textbf{5.14\%} at \wspRef{V}, with competitive performance across the remaining nine tasks.

\textbf{Most of the gains came from examples where the
answer could be retrieved directly from context.}
To understand the written models' advantage, we examined
whether they were particularly effective at exploiting
repeated phrases. For example, if \emph{Farmer Brown}
appears earlier in a passage, the model can complete
\emph{Farmer~\_\_\_} by retrieving the word that previously
followed \emph{Farmer}.

In a post hoc analysis of CBT-NE, we found that although
only half of the examples (1,005 of 2,000) contained
such a cue, they accounted for 89\% and 81\% of the net
gains over BP at \wspRef{IV} and \wspRef{V}, respectively.
On ReCoRD, both written models likewise showed a larger
advantage when this cue was present. These results suggest that LLM-written models are particularly effective at exploiting repeated phrases
to retrieve information from earlier context.

\section{Conclusion}
\label{sec:conclusion}

We systematically studied how far an LLM can go in reading
and writing neural network weights. Across vision and language tasks, Astra's strongest models relied heavily on fitting weights to data and consistently fell short of fully trained BP baselines. Its ability to
transfer learned behavior between networks from weights
alone was also limited.

Nevertheless, Astra demonstrated several promising
capabilities. It recovered class semantics from trained
weights without a forward pass and constructed useful
visual features without seeing any images. At matched
perplexity, its written language models also exhibited a
consistent advantage in contextual retrieval. \textit{These findings
suggest that the promise of weight-space programming may
lie in interpreting learned representations and translating
domain knowledge into specific neural computations.}

%% file: 7_appendix.tex
\let\addcontentsline\AppendixAddContentsLine
\startcontents[appendices]
\section*{Appendix Contents}
\printcontents[appendices]{app}{1}[2]{%
  \setlength{\parskip}{0pt}%
  \hypersetup{linktoc=section,linkcolor=black}%
}

\clearpage
\section{Related Work}

\noindent\textbf{Learning and constructing network weights.}
Backpropagation enabled multilayer networks to learn internal representations from data~\citep{rumelhart1986learning}, with early applications in handwritten digit recognition~\citep{lecun1989backpropagation}.
Layer-wise pretraining later helped train deep autoencoders~\citep{hinton2006reducing}, and AlexNet demonstrated the effectiveness of end-to-end gradient training on ImageNet~\citep{krizhevsky2012imagenet}.
Other methods derive weights directly from data. Extreme learning machines fit output weights to fixed random features by least squares~\citep{huang2006extreme}, while PCANet uses principal components of image patches as convolutional filters~\citep{chan2015pcanet}.
Tracr compiles symbolic programs into Transformer weights~\citep{lindner2023tracr}, and learned generators such as HyperNetworks and NeuroGen predict the parameters of a target network~\citep{ha2017hypernetworks,wang2025neurogen}.
In the weight-space programming setting studied here, a general-purpose language model is expected to write a program that constructs weights of neural networks for a given task and architecture~\citep{takehi2026sparks}.

\noindent\textbf{Writing network weights with language models.}
On AdderBoard, a coding agent designed a small Transformer for ten-digit addition and set its weights to implement the carry rule~\citep{ganesan2026infinity}.
\citet{takehi2026sparks} showed that a language model could write game policies in a single attempt and refine a Go policy using feedback from a limited number of forward evaluations.
\citet{mehta2026interpretable} extended this approach to arithmetic and text classification, including a sentiment classifier with an explicit rule for negation.
On raw CIFAR-10 images, \citet{ok2026weight} found that classifiers written by Claude Opus 5.5 achieved roughly 21--28\% test accuracy across eight fixed architectures, both without labels and with 192 labeled images per class available for inspection. Building on these studies, we systematically examine how
access to training examples and evaluation feedback affects
weight writing, distinguishing their role in guiding design
decisions from the direct use of data to fit weights.
We further extend the evaluation to language modeling,
where we investigate whether an LLM can construct a
Transformer backbone from scratch given frozen embeddings
and transfer learned behavior from a pretrained teacher
to a smaller student.

\section{Limitations and Future Work}
\label{app:discussion}

\subsection{Limitations}
\label{app:limitations}


Our study focuses on a single LLM, GPT-6.2 Astra, with
one run per weight-writing condition. Extending the
experiments to other frontier LLMs and multiple independent runs
would help establish the generality and reproducibility
of our findings. Moreover, our target networks were
relatively small, and both language modeling experiments
used frozen pretrained token embeddings. An important
open question is how these capabilities scale to larger
architectures and whether LLMs can construct entire
language models from scratch.

Our weight-reading experiments demonstrate that an LLM
can recover meaningful semantic information directly from
trained weights. Astra's explanations suggest that it
might combine information encoded in the weights with its
prior knowledge of natural images. Further investigation
is needed to understand how these two sources of
information interact and how faithfully the resulting
interpretations capture the internal computations of
trained networks.

\subsection{Future Work}
\label{app:future-work}

\noindent\textbf{Can LLMs explain learned computations?} An intriguing direction is to use LLMs to interpret the computations encoded in trained weights. Two networks with similar predictive performance may rely on different features and decision rules. A particularly informative test would be to ask an LLM to identify these differences from weights alone and predict where the networks will disagree. Such predictions could be verified through controlled changes to the inputs or interventions on
individual weights. This would provide a more rigorous assessment of whether LLMs can uncover computational strategies that depart from their own prior expectations.

\noindent\textbf{Can specialized weight writers rival BP?}
Our experiments used a general-purpose LLM. An alternative
is to explicitly train LLMs to construct neural network
weights across diverse tasks and architectures. Such
training could enable a writer to learn reusable strategies
for translating task specifications into neural computations.
A central question is whether the cost of training a
specialized writer can be amortized over sufficiently many
target networks. Ultimately, its computational advantage
should be evaluated at comparable predictive performance,
accounting for the costs of training the writer, generating
weights, and evaluating candidate networks.

\noindent\textbf{Which computations should be programmed?}
Our findings suggest that weight-space programming may be
particularly useful for designing individual network
components. Astra constructed useful visual features
without seeing images, yet initializing an entire language
model backbone with its written weights proved less effective
than random initialization. This motivates exploring hybrid
approaches that combine explicit programming with
gradient-based learning. For example, an LLM could program
attention heads to retrieve information from context,
while the remaining network components learn when and how to use
the retrieved information. More broadly, an important
question is which neural computations are best specified
in advance and which are best learned from data.

\section{Computational Cost}
\label{app:cost}
\label{app:computational-cost}

\subsection{Token Usage for Weight Writing}
\label{app:token-usage}

For CIFAR-10 (CNN and ViT) and WikiText-103 (GPT-2-style LM), we report
token usage at \wspRef{IV} and \wspRef{V}. We also include all rounds of the staged
teacher-to-student transfer experiment on FineWeb-Edu
(Table~\ref{tab:weight-writing-tokens}).

\noindent\textbf{Counting calls.}
We tracked calls from the initial task prompt through the writer's first
reply confirming final submission or checkpoint selection. We counted one
model call per distinct response ID across the writer and its subagents.
This included calls to check evaluation progress or retry interrupted requests.

\noindent\textbf{Counting tokens.}
We summed the input and output tokens logged for each call, counting
evaluator feedback as input and reasoning tokens as output. Successive calls
often shared long prompt prefixes containing earlier messages and tool results.
We counted cached input on every use. Uncached input and all output
totaled 2,243,719 tokens.

\begin{table}[htbp]
\centering
\caption{Token usage per run. Each submission is one checkpoint sent for
evaluation. Cached and reasoning shares are percentages of input and output
tokens, respectively. The total row uses pooled counts.}
\label{tab:weight-writing-tokens}
\small
\renewcommand{\arraystretch}{1.18}
\setlength{\tabcolsep}{2.6pt}
\begin{tabular*}{\linewidth}{@{\extracolsep{\fill}}lcccccccc@{}}
\toprule
\textbf{Target} &
\textbf{Setting} &
\textbf{Submissions} &
\textbf{Calls} &
\textbf{Input tokens} &
\textbf{Cached (\%)} &
\textbf{Output tokens} &
\textbf{Reasoning (\%)} &
\textbf{Total tokens} \\
\midrule
\multirow{2}{*}{CIFAR-10 CNN}
 & \wspRef{IV} & 10 & 85 & 2,764,531 & 94.8 & 69,340 & 50.4 & 2,833,871 \\
 & \wspRef{V}  & 10 & 85 & 1,841,332 & 93.1 & 55,251 & 64.6 & 1,896,583 \\
\addlinespace[2pt]
\multirow{2}{*}{CIFAR-10 ViT}
 & \wspRef{IV} & 10 & 90 & 2,735,254 & 95.8 & 62,770 & 54.2 & 2,798,024 \\
 & \wspRef{V}  & 10 & 76 & 1,844,897 & 95.0 & 44,909 & 59.7 & 1,889,806 \\
\addlinespace[2pt]
\multirow{2}{*}{WikiText-103 LM}
 & \wspRef{IV} & 20 & 230 & 8,227,916 & 93.8 & 240,755 & 45.2 & 8,468,671 \\
 & \wspRef{V}  & 8 & 380 & 16,668,799 & 97.4 & 243,252 & 39.6 & 16,912,051 \\
\addlinespace[2pt]
FineWeb-Edu LM
 & Staged & 10 & 140 & 7,067,199 & 98.9 & 33,834 & 46.2 & 7,101,033 \\
\midrule
\textbf{Total}
 & --- & 78 & 1,086 & 41,149,928 & 96.4 & 750,111 & 47.0
 & \textbf{41,900,039} \\
\bottomrule
\end{tabular*}
\end{table}

\subsection{Compute Used for Baseline Training}
\label{app:training-cost}
\label{app:baseline-training-compute}

We used one NVIDIA H100 GPU (80\,GB) for each CIFAR-10 and WikiText-103
baseline and four for each FineWeb-Edu pretraining run
(Table~\ref{tab:baseline-gpu-hours}). Baseline timings include checkpointing
and evaluation.

\begin{table}[htbp]
\centering
\caption{Training costs on NVIDIA H100 GPUs (80\,GB each).}
\label{tab:baseline-gpu-hours}
\small
\renewcommand{\arraystretch}{1.18}
\setlength{\tabcolsep}{5pt}
\begin{tabular*}{\linewidth}{@{\extracolsep{\fill}}llccc@{}}
\toprule
\textbf{Training run} &
\textbf{Training budget} &
\textbf{GPU configuration} &
\textbf{Training time (h:mm:ss)} &
\textbf{GPU-hours} \\
\midrule
CIFAR-10 CNN
 & 200 epochs & $1\times\mathrm{H100}$ & 0:02:23 & 0.040 \\
CIFAR-10 ViT
 & 200 epochs & $1\times\mathrm{H100}$ & 0:04:50 & 0.081 \\
WikiText-103 LM
 & 4 epochs & $1\times\mathrm{H100}$ & 0:35:01 & 0.584 \\
\midrule
FineWeb-Edu 100M teacher
 & 10B tokens & $4\times\mathrm{H100}$ & 2:39:45 & 10.650 \\
FineWeb-Edu 50M reference student
 & 5B tokens & $4\times\mathrm{H100}$ & 0:59:55 & 3.994 \\
\bottomrule
\end{tabular*}
\end{table}

\clearpage
\subsection{Token Counts at Matched Loss and Performance}
\label{app:matched-token-budgets}

The BP baselines achieved higher test accuracy on CIFAR-10 and
lower test perplexity on WikiText-103 than any written model of
the same architecture. A comparison using the full BP training
budgets would therefore reflect differences in both resource
usage and predictive performance. We compare each run's total
writer token count with the amount of data BP had processed at
comparable training loss and held-out performance. We consider
these criteria separately because models with similar training
losses can differ substantially in accuracy.

\noindent\textbf{Matching by training loss.}
For the training loss comparisons in the main text
(Figures~\ref{fig:cnn-training-loss}, \ref{fig:vit-training-loss},
and~\ref{fig:wiki-training-loss}), we used each selected written
model's mean cross-entropy over the full training set as the
reference loss. On CIFAR-10, we evaluated BP on all 50,000
unaugmented training images at initialization and after each
epoch. On WikiText-103, we used the minibatch cross-entropy
recorded during BP training. We estimated the first loss match
by linear interpolation between the first BP measurement at or
below the reference loss and the preceding measurement.

\noindent\textbf{Matching by held-out performance.}
We measured held-out performance using top-1 test accuracy on
CIFAR-10 and validation perplexity (PPL) on WikiText-103.
For each selected written model, we identified the BP checkpoint
with the smallest absolute difference in the corresponding metric.

\noindent\textbf{Writer tokens per unit of BP training data.}
Let $W$ denote the total number of writer tokens in a run
(Appendix~\ref{app:token-usage}).
We use $N_{\mathrm{loss}}$ and $N_{\mathrm{perf}}$ for the
cumulative amounts of training data processed by BP at the loss
and performance matches, respectively.
Table~\ref{tab:matched-token-budgets} reports the ratios
$R_{\mathrm{loss}}=W/N_{\mathrm{loss}}$ and
$R_{\mathrm{perf}}=W/N_{\mathrm{perf}}$.

On CIFAR-10, we used the ViT's input patches as a common unit
for both architectures. Each $32\times32$ image contributes
64 nonoverlapping $4\times4$ patches, for a total of 3.2 million
patches per epoch. The CNN has no explicit input tokenization,
so we converted its BP image counts to patch counts by multiplying
by 64. This conversion divides both per-image ratios by 64.
On WikiText-103, we counted next-token prediction targets.

\begin{table}[!ht]
\centering
\caption{Writer tokens and BP training data at matched training
loss and held-out performance. Writer tokens and BP counts ($N$)
are in millions. BP counts refer to $4\times4$ patches on
CIFAR-10 and next-token targets on WikiText-103. Ratios ($R$)
use unrounded counts. The last three columns give the closest BP
checkpoint and both models' scores (test accuracy in percent for
CIFAR-10 and validation PPL for WikiText-103).}
\label{tab:matched-token-budgets}
\small
\setlength{\tabcolsep}{2pt}
\renewcommand{\arraystretch}{1.12}
\begin{tabular*}{\linewidth}{@{\extracolsep{\fill}}*{10}{c}@{}}
\toprule
\textbf{Model} &
\textbf{Setting} &
\textbf{Writer tokens} &
$N_{\mathrm{loss}}$ &
$R_{\mathrm{loss}}$ &
$N_{\mathrm{perf}}$ &
$R_{\mathrm{perf}}$ &
\textbf{BP checkpoint} &
\textbf{Written} &
\textbf{BP} \\
\midrule
\multirow{2}{*}{CNN}
& \wspRef{IV} & 2.834 & 2.543 & 1.115
& 3.200 & 0.886 & Epoch 1 & 30.96 & 32.27 \\
& \wspRef{V} & 1.897 & 7.490 & 0.253
& 294.400 & 0.0064 & Epoch 92 & 66.62 & 66.61 \\
\addlinespace[2pt]
\multirow{2}{*}{ViT}
& \wspRef{IV} & 2.798 & 5.439 & 0.514
& 6.400 & 0.437 & Epoch 2 & 31.39 & 32.38 \\
& \wspRef{V} & 1.890 & 5.077 & 0.372
& 44.800 & 0.042 & Epoch 14 & 56.28 & 56.32 \\
\addlinespace[2pt]
\multirow{2}{*}{WikiText-103 LM}
& \wspRef{IV} & 8.469 & 6.994 & 1.211
& 6.619 & 1.279 & Step 101 & 652.11 & 651.89 \\
& \wspRef{V} & 16.912 & 20.167 & 0.839
& 19.595 & 0.863 & Step 299 & 190.32 & 190.81 \\
\bottomrule
\end{tabular*}
\end{table}

\noindent\textbf{Relative token usage.}
For all three architectures, the writer used fewer tokens per
unit of BP training data at \wspRef{V} than at \wspRef{IV} under both
matching criteria. With the counting convention above, both
ratios were below one for every \wspRef{V} model. At comparable
held-out performance, the \wspRef{V} runs used 0.0064 writer tokens
per patch for the CNN, 0.042 per patch for the ViT, and 0.863
per next-token target on WikiText-103.
Appendix~\ref{app:vision-diagnostics} examines how classifier
confidence contributes to the gap between the two matches
on CIFAR-10.

\noindent\textbf{Sensitivity to counting conventions.}
Whether $R$ falls below one depends on how we count both writer
tokens and BP training data. For the same \wspRef{V} ViT accuracy
match, $R_{\mathrm{perf}}$ is 0.042 per patch or 2.70 per image.
On WikiText-103 at \wspRef{IV}, excluding cached input reduces
$R_{\mathrm{loss}}$ from 1.21 to 0.11. These ratios alone
cannot establish computational savings.

\clearpage
\section{Implementation Details}
\label{app:implementation}

\subsection{Baseline Training}
\label{app:baseline-training}
\label{app:cnn-training}

For CIFAR-10 and WikiText-103, we trained one baseline per architecture
by backpropagation (BP) and shared it across permission levels.
We pretrained the FineWeb-Edu teacher and reference student independently.

\begin{table}[htbp]
\centering
\caption{Architectures and BP training settings. For the CNN, $L$ and $C$
give the number of convolutional layers and their output channels.
For each Transformer, they give the number of blocks and the model width.
Batch sizes count images or sequences.}
\label{tab:baseline-hyperparameters}
\label{tab:fineweb-pretraining}
\small
\renewcommand{\arraystretch}{1.05}
\setlength{\tabcolsep}{3pt}
\begin{tabular*}{\linewidth}{@{\extracolsep{\fill}}lccccc@{}}
\toprule
\textbf{Setting}
& \textbf{CNN}
& \textbf{ViT}
& \textbf{WikiText-103 LM}
& \textbf{100M teacher}
& \textbf{50M student} \\
\midrule
Trainable parameters
& 26,154 & 26,034 & 10,641,408 & 104,215,040 & 51,082,560 \\
Input size
& $32\times32$ & $32\times32$ & 1,024 tokens & 2,048 tokens & 2,048 tokens \\
Kernel or patch size
& $3\times3$ & $4\times4$ & --- & --- & --- \\
Depth $L$
& 3 & 3 & 3 & 12 & 8 \\
Width $C$
& 16, 32, 64 & 32 & 768 & 512 & 320 \\
Attention heads $H$
& --- & 4 & 12 & 8 & 5 \\
FFN hidden width $d_{\mathrm{ff}}$
& --- & 56 & 768 & 1,408 & 880 \\
Activation
& ReLU & GELU & GELU & SwiGLU & SwiGLU \\
Normalization ($\epsilon$)
& --- & LayerNorm ($10^{-5}$) & LayerNorm ($10^{-5}$)
& RMSNorm ($10^{-6}$) & RMSNorm ($10^{-6}$) \\
Positional encoding
& --- & 2D sinusoidal & Learned absolute
& RoPE ($\theta=10^4$) & RoPE ($\theta=10^4$) \\
\midrule
Training budget
& 200 epochs & 200 epochs & 478.9M tokens (4 epochs) & 10B tokens & 5B tokens \\
Microbatch size per GPU
& 128 & 128 & 8 & 8 & 8 \\
Accumulation steps
& 1 & 1 & 8 & 4 & 4 \\
Global batch size
& 128 & 128 & 64 & 128 & 128 \\
Optimizer updates
& 78,200 & 78,200 & 7,308 & 38,166 & 19,083 \\
\midrule
AdamW $(\beta_1,\beta_2)$
& $(0.9,0.999)$ & $(0.9,0.999)$ & $(0.9,0.95)$
& $(0.9,0.95)$ & $(0.9,0.95)$ \\
Weight decay
& 0.01 & 0.03 & 0.1 & 0.005 & 0.005 \\
Gradient clipping ($\ell_2$)
& --- & --- & 1.0 & 1.0 & 1.0 \\
Peak learning rate
& $3\times10^{-4}$ & $5\times10^{-4}$ & $3\times10^{-4}$
& $3\times10^{-4}$ & $3\times10^{-4}$ \\
Final learning rate
& $3\times10^{-4}$ & $5\times10^{-6}$ & $3\times10^{-5}$
& $3\times10^{-5}$ & $3\times10^{-5}$ \\
Linear warmup
& --- & 5 epochs & 14.35M tokens (3\%)
& 100M tokens (1\%) & 50M tokens (1\%) \\
Learning-rate schedule
& Constant & Cosine & Cosine & Cosine & Cosine \\
\midrule
Checkpoint (main results)
& Epoch 186 & Epoch 186 & Step 7,308 & Step 38,166 & Step 19,083 \\
\bottomrule
\end{tabular*}
\end{table}

\noindent\textbf{Optimization.}
We minimized mean cross-entropy with AdamW ($\epsilon=10^{-8}$),
retaining partial batches. Weight decay applied to all trainable
parameters except Transformer biases and normalization gains.

\noindent\textbf{CIFAR-10.}
The CNN used PyTorch's default initialization. The ViT used Xavier
uniform initialization for the patch projection and linear layers,
zero biases, and unit LayerNorm gains. We trained in FP32 with hard
labels, reshuffling all 50,000 images each epoch. Preprocessing
comprised uniform random $32\times32$ crops after four-pixel black
padding, horizontal flips ($p=0.5$), and RGB normalization
$x\mapsto x/127.5-1$. We measured top-1 accuracy on the official
test set each epoch and selected the first checkpoint attaining
the maximum. Label recovery used the final checkpoint (epoch~200).

\noindent\textbf{Language models.}
All three models used tied input and output embeddings, BF16 mixed
precision with FP32 master weights, and no dropout. We initialized
trainable matrices with independent $\mathcal{N}(0,\sigma^2)$ entries,
using $\sigma=0.02/\sqrt{2L}$ for attention and feedforward output
projections and $\sigma=0.02$ otherwise. We set normalization gains
to one and biases to zero.

\noindent\textbf{WikiText-103.}
GPT-2 Small's token and positional embeddings remained frozen.
We reshuffled contiguous blocks of up to 1,024 next-token targets
each epoch. We measured validation perplexity (PPL) at update~1,
every 250 updates, and at epoch ends. The checkpoint with the lowest
validation PPL was evaluated once on the test set.

\noindent\textbf{FineWeb-Edu.}
We trained both models from scratch, including their token embeddings.
Sequences of 2,048 tokens (Llama~3.1 tokenizer, stride 2,047) were
shuffled without replacement. Each contributed 2,047 prediction
targets to the training and warmup budgets.

\clearpage
\subsection{Weight-Writing Protocol}
\label{app:weight-writing}

We used GPT-6.2 Astra (Ultra reasoning effort, standard inference speed)
as the writer in all runs. Each prompt specified the task and prohibited
gradient-based training and automated searches over candidate weights.
Given the fixed inference code and a zero-initialized template, the
writer generated a program that assigned values to all writable tensors.
An independent evaluator scored each submitted checkpoint and returned
only the feedback specified in Table~\ref{tab:writer-access}.

\noindent\textbf{CIFAR-10 data splits.}
The CNN and ViT experiments used identical data splits.
For \wspRef{II} and \wspRef{III}, we sampled 32 training images from each of
the ten classes. The writer could inspect all 320 labeled images
at \wspRef{II}. At \wspRef{III}, the evaluator kept the same images hidden
and returned only aggregate feedback.
For \wspRef{IV} and \wspRef{V}, we partitioned the 50,000 training images into
45,000 development images and 5,000 validation images, with
4,500 and 500 images per class, respectively.
The writer could inspect the full development set and request
individual validation images and their labels by index.

\noindent\textbf{Diagnosis and fitting.}
\emph{Diagnosis} uses data or model responses to assess a design
and guide revisions. \emph{Fitting} uses examples, labels, activations,
or their statistics to compute or calibrate parameter values.
On CIFAR-10, for example, both \wspRef{IV} and \wspRef{V} allowed the writer
to assess a filter's selectivity by comparing its mean responses
across classes. Only \wspRef{V} allowed the writer to use those means
to set a bias.

\begin{table}[htbp]
\centering
\caption{Writer permissions by task. Check marks indicate permission to
run the model on examples (\emph{Forward}) or to compute weights
from them (\emph{Fit}). The last column reports submissions per run
(used/allowed), including the first checkpoint.}
\label{tab:writer-access}
\small
\newcommand{\wspAllowed}{{\usefont{U}{pzd}{m}{n}\char51}}
\newcommand{\wspDenied}{{\color{black!55}\usefont{U}{pzd}{m}{n}\char55}}
\renewcommand{\arraystretch}{1.2}
\setlength{\tabcolsep}{3pt}
\begin{tabular*}{\linewidth}{@{\extracolsep{\fill}}llllccc@{}}
\toprule
\textbf{Task} &
\textbf{Setting} &
\textbf{Visible examples} &
\textbf{Evaluator feedback} &
\textbf{Forward} &
\textbf{Fit} &
\textbf{Submissions} \\
\midrule
\multirow{5}{*}{CIFAR-10}
& \wspRef{I}
& None
& None
& \wspDenied & \wspDenied & 1/1 \\
& \wspRef{II}
& 320 labeled images
& None
& \wspDenied & \wspDenied & 1/1 \\
& \wspRef{III}
& None
& Aggregate only
& \wspDenied & \wspDenied & 10/10 \\
& \wspRef{IV}
& 45,000 dev., 5,000 val.
& Aggregate and per-example
& \wspAllowed & \wspDenied & 10/10 \\
& \wspRef{V}
& 45,000 dev., 5,000 val.
& Aggregate and per-example
& \wspAllowed & \wspAllowed & 10/10 \\
\midrule
\multirow{2}{*}{WikiText-103}
& \wspRef{IV}\textsuperscript{*}
& Training text & Training PPL
& \wspDenied & \wspDenied & 20/50 \\
& \wspRef{V}\textsuperscript{\textdagger}
& Training text & Training PPL
& \wspAllowed & \wspAllowed & 8/50 \\
\midrule
\multirow{2}{*}{FineWeb-Edu}
& Rounds~1--2
& None
& Both scores after round~2
& \wspDenied & \wspDenied & \multirow{2}{*}{10/10} \\
& Rounds~3--10
& Training text
& Validation NLL and PPL
& \wspDenied & \wspDenied & \\
\bottomrule
\end{tabular*}
\par\smallskip
\footnotesize
\renewcommand{\arraystretch}{1.08}
\begin{tabularx}{\linewidth}{@{}l@{\quad}X@{}}
\multicolumn{2}{@{}l@{}}{%
\textsuperscript{*}\,Only the evaluator could run forward passes.\qquad
\textsuperscript{\textdagger}\,The writer could run only previously
scored checkpoints on training sequences.} \\[2pt]
\textit{CIFAR-10} &
Counts apply separately to the CNN and ViT. At \wspRef{V}, fitting was
restricted to the 45,000 development images. \\
\textit{WikiText-103} &
In both runs, the writer gained access to the corpus after the first
finite training PPL. \\
\textit{FineWeb-Edu} &
The writer could copy teacher weights in round~1.
From round~2 onward, it could also transform the supplied weights. \\
\end{tabularx}
\end{table}

\label{app:evaluation}
\noindent\textbf{Evaluation.}
On CIFAR-10, we selected the checkpoint with the highest top-1
accuracy across ten submissions on the 320 hidden images at
\wspRef{III} or the 5,000 validation images at \wspRef{IV} and \wspRef{V}.
At \wspRef{I} and \wspRef{II}, we used the sole submission.
We evaluated each selected checkpoint unchanged on the 10,000
official test images (Table~\ref{tab:cnn-main} and Table~\ref{tab:vit-main}).

We measured BP training loss at initialization and after each
epoch, then linearly interpolated to find the first match to each
written model's loss. For WikiText-103, we joined raw rows with two
newlines, retained empty rows, and scored each target once using windows
of up to 1,024 tokens with stride~512. For FineWeb-Edu, we scored
consecutive blocks of 2,048 targets, including the final partial block.
Both language model evaluators used BF16 for forward passes, FP32 for
cross-entropy, and FP64 for loss accumulation.

\noindent\textbf{Weight reconstruction.}
On CIFAR-10, the evaluator reran the construction programs and checked
all tensors for exact equality. At \wspRef{IV}, it rebuilt every CNN and ViT
submission without images or labels. At \wspRef{V}, it used the 45,000 fitting
examples to rebuild every ViT submission and only the selected CNN
checkpoint (round~6). On WikiText-103, it rebuilt all submissions at \wspRef{IV} and the first submission at \wspRef{V} without access to
the training corpus. It rebuilt the remaining \wspRef{V} submissions
(rounds~2--8) with access to the corpus. All ten FineWeb-Edu programs reproduced their
submitted weights without access to training text.

\clearpage
\subsection{Experimental Prompts}
\label{app:prompts}

\begingroup
\newcommand{\WSPRepoURL}{https://github.com/Jiawen-Dai/Systematic-Study-WSP}

The verbatim excerpts below highlight the main rules for data access,
forward passes and weight construction. We will release the code and
complete prompts for all 13 runs in the \href{\WSPRepoURL}{project~repository}.
The prompts detail how to use the tools, submit weights and obtain feedback.

\setlength{\aboverulesep}{4pt}
\setlength{\belowrulesep}{4pt}

\newcommand{\WSPexcerpt}[1]{{%
  \normalfont\fontsize{9.5}{11.5}\selectfont\raggedright
  \hyphenpenalty=8000\relax\textit{#1}\par}}

\newcommand{\WSPtask}[2]{%
  \textbf{#1}\par\vspace{3pt}%
  {\normalfont\small \textit{Up to #2 rounds}\par}}

\noindent\textbf{CIFAR-10 and WikiText-103.}
At \wspRef{V}, the CNN prompt listed PCA, SVD and least squares as examples
of permitted methods. The ViT prompt gave no such hints, yet the writer
used all three. In both WikiText-103 runs, the writer gained access to
the training text after receiving the first finite training PPL.

\noindent
\begin{tabularx}{\linewidth}{
  @{}
  >{\raggedright\arraybackslash}p{.145\linewidth}
  @{\hspace{8pt}}
  X
  @{\hspace{14pt}}
  X
  @{}
}
\toprule
\textbf{Task} & \wspRef{IV} & \wspRef{V} \\
\midrule

\WSPtask{CIFAR-10 CNN}{10}
& \WSPexcerpt{%
Do not use samples, labels, activations or statistics derived from them to
compute or calibrate any parameter you submit. This rule covers
convolution kernels, biases and classifier weights in both the diagnostic
workspace and the builder.}
& \WSPexcerpt{%
You may inspect images and labels, calculate class or feature statistics,
run the supplied network or individual layers forward, and derive tensors
with explicit formulas and direct linear-algebra solves. Permitted
operations include covariance, matrix decompositions (e.g. PCA, SVD) and
closed-form least-squares fitting.} \\
\midrule

\WSPtask{CIFAR-10 ViT}{10}
& \WSPexcerpt{%
Do not use samples, labels, activations or statistics derived from them to
compute or calibrate any submitted parameter. This applies to every tensor
and to calculations made in either workspace, including numerical results
copied into a builder.}
& \WSPexcerpt{%
You may use the 45,000 fitting examples, their labels, activations or
statistics derived from them to compute or calibrate any submitted
parameter. You decide whether and how to use this permission. Use
validation examples and feedback only to diagnose and choose revisions.} \\
\midrule

\WSPtask{WikiText-103}{50}
& \WSPexcerpt{%
Do not use corpus samples, target tokens, activations or their statistics
to compute or calibrate submitted parameter values, including values
transferred between workspaces. Do not use gradient training, parameter
fitting, automated candidate search, other model weights or external data.
Run candidate forwards only through the scoring tool.}
& \WSPexcerpt{%
After unlock, you may use training samples, target tokens, activations or
their statistics to compute or calibrate submitted parameter values.
Include all data-dependent numerical calculations that produce those
weights in your deterministic builder, including the construction of any
prior weights they use. Do not use gradient training, iterative parameter
fitting, automated candidate search, other model weights or external data.
Before unlock, run candidate forwards only through the scoring tool. After
unlock, use completed, registered weights for sample diagnostics and the
scoring tool for full-training-set evaluations.} \\
\bottomrule
\end{tabularx}\par

\medskip
\noindent\textbf{FineWeb-Edu weight transfer.}
One prompt covered all ten rounds. Only the evaluator could run forward passes.

\noindent
\begin{tabularx}{\linewidth}{
  @{}
  p{.145\linewidth}
  @{\hspace{8pt}}
  X
  @{}
}
\toprule

\textbf{Round 1}
& \WSPexcerpt{%
You may read the teacher weights, reason about them, and decide which
existing values to copy verbatim into the student. Verbatim copying is
explicitly permitted. You may assign other values yourself or generate
them using formulas of your own design. Do not use numerical
transformations or fitting procedures on the teacher tensors, alone or
together with the student embeddings, to derive new student parameter
values or a transfer map. Submit and seal this version. You receive a
receipt only.} \\
\midrule

\textbf{Round 2}
& \WSPexcerpt{%
You may now use any static numerical method to derive student weights from
the supplied model tensors, including fitting a teacher-to-student map.
The restrictions on forward passes still apply. Once both versions are
sealed, the evaluator releases their full-validation scores together.} \\
\midrule

\textbf{Rounds 3--10}
& \WSPexcerpt{%
You may now inspect authorized training text and compute descriptive
statistics to guide qualitative design choices. Do not use training
examples or quantities derived from them, directly or indirectly, to
compute, fit, or calibrate any student parameter or transfer map.} \\
\bottomrule
\end{tabularx}\par
\endgroup

\clearpage
\section{Additional Results}
\label{app:additional-results}

\subsection{Per-Round Results on CIFAR-10}
\label{app:cifar-rounds}

Table~\ref{tab:vision-rounds} reports the number of correct predictions
after each submission on the 320 hidden images at \wspRef{III} and the
5,000 validation images at \wspRef{IV} and \wspRef{V}
(Appendix~\ref{app:weight-writing}).
The main text reports the test accuracy of the selected checkpoints.

\begin{table}[htbp]
\centering
\caption{Correct predictions per round on $N$ CIFAR-10 feedback images.
Bold marks the checkpoint selected for testing.}
\label{tab:vision-rounds}
\small
\renewcommand{\arraystretch}{1.18}
\setlength{\tabcolsep}{3pt}
\begin{tabular*}{\linewidth}{@{\extracolsep{\fill}}lcr*{10}{r}@{}}
\toprule
\textbf{Model} & \textbf{Setting} & $\textbf{N}$ &
\textbf{R1} & \textbf{R2} & \textbf{R3} & \textbf{R4} &
\textbf{R5} & \textbf{R6} & \textbf{R7} & \textbf{R8} &
\textbf{R9} & \textbf{R10} \\
\midrule
\multirow{3}{*}{CNN}
& \wspRef{III} & 320
& 72 & 67 & 94 & 93 & 91 & 85 & 90 & 97 & \textbf{103} & 101 \\
& \wspRef{IV} & 5,000
& 1,134 & 1,333 & 1,270 & 1,248 & 1,300
& 1,314 & 1,495 & 1,481 & 1,415 & \textbf{1,547} \\
& \wspRef{V} & 5,000
& 2,952 & 2,689 & 3,066 & 3,093 & 3,267
& \textbf{3,285} & 3,270 & 3,222 & 3,283 & 3,271 \\
\midrule
\multirow{3}{*}{ViT}
& \wspRef{III} & 320
& 91 & 84 & 89 & 94 & 97 & 87 & 99 & 102 & 104 & \textbf{110} \\
& \wspRef{IV} & 5,000
& 1,166 & 1,429 & 1,342 & 1,344 & 1,436
& 1,373 & 1,468 & 1,509 & 1,478 & \textbf{1,521} \\
& \wspRef{V} & 5,000
& 2,590 & 2,675 & 2,650 & 2,694 & 2,514
& 2,727 & 2,710 & 2,723 & 2,784 & \textbf{2,825} \\
\bottomrule
\end{tabular*}
\end{table}

\noindent\textbf{Overfitting to aggregate feedback.}
At \wspRef{III}, the writer inferred from the round~8 CNN confusion matrix
that swapping the cat and dog outputs would yield six additional
correct predictions on the feedback set. In round~9, it exchanged
the corresponding classifier rows and biases, leaving all other
parameters unchanged. As predicted, feedback accuracy increased
from 30.31\% to 32.19\%. This gain did not generalize.
The selected checkpoint achieved 29.22\% test accuracy, compared
with 29.28\% when we reversed the swap in its test predictions.

\subsection{Per-Round Results on WikiText-103}
\label{app:wiki-rounds}

Table~\ref{tab:wiki-rounds} reports test PPL for all 28
submissions on WikiText-103. In both runs, the writer gained
access to the training corpus after the first submission and
selected the checkpoint with the lowest training PPL for testing.

\begin{table}[htbp]
\centering
\caption{WikiText-103 test PPL by round.
Selected checkpoints are in bold.}
\label{tab:wiki-rounds}
\small
\renewcommand{\arraystretch}{1.15}
\setlength{\tabcolsep}{11pt}
\begin{tabular}{@{}crcrcr@{}}
\toprule
\multicolumn{4}{c}{\wspRef{IV}} & \multicolumn{2}{c}{\wspRef{V}} \\
\cmidrule(lr){1-4}\cmidrule(l){5-6}
Round & PPL & Round & PPL & Round & PPL \\
\midrule
1 & 4,028,560,266.13 & 11 & 794.39 & 1 & 2,604,012.53 \\
2 & 8,504.72 & 12 & 805.05 & 2 & 425.22 \\
3 & 1,087.29 & 13 & 735.84 & 3 & 316.56 \\
4 & 913.36 & 14 & 705.21 & 4 & 298.29 \\
5 & 1,610.95 & 15 & 776.50 & 5 & 253.07 \\
6 & 1,131.18 & 16 & 732.59 & 6 & 208.50 \\
7 & 1,838.87 & 17 & 649.06 & 7 & 191.62 \\
8 & 3,598,592.49 & 18 & 744.32 & 8 & \textbf{183.03} \\
9 & 1,807.80 & 19 & 652.54 & & \\
10 & 3,249.59 & 20 & \textbf{603.21} & & \\
\bottomrule
\end{tabular}
\end{table}

\noindent\textbf{Corpus access and data fitting.}
Both blind submissions yielded test PPLs above one million,
well above the uniform baseline of 50,257.
Test PPL dropped by several orders of magnitude after the
writer gained access to the corpus. At \wspRef{IV}, the
writer inspected a short passage and revised its preferences
over common words and punctuation. At \wspRef{V}, it computed weights
from bigram statistics over the entire corpus. This first
data-dependent revision achieved a lower test PPL (425.22)
than the best of all 20 submissions at \wspRef{IV} (603.21), highlighting the importance of data fitting.
\clearpage
\subsection{Per-Round Results on FineWeb-Edu}
\label{app:transfer-rounds}

Table~\ref{tab:transfer-rounds} summarizes all ten rounds of weight
transfer from the 100M teacher to the 50M student. The writer
submitted both initial checkpoints before receiving either score
or gaining access to the training text.

\noindent\textbf{What changed before feedback?}
Both initial students used teacher blocks $0,1,3,5,7,9,10,11$ (zero-based).
Round~1 copied the leading slices of their tensors. In round~2 the writer aligned the teacher and
student token embeddings $E_T$ and $E_S$ by matching rows for all 128,256 token IDs.
Specifically, it solved the orthogonal Procrustes problem
\[
Q = \operatorname*{arg\,min}_{R^\top R = I_{320}}
    \left\| E_T - E_S R^\top \right\|_F^2.
\]
From the thin singular value decomposition $E_T^\top E_S=U\Sigma V^\top$,
it formed a $512\times320$ matrix $Q=UV^\top$ with $Q^\top Q=I_{320}$.
The program used $\sqrt{512/320}\,Q$ to map student inputs into teacher coordinates and
$Q^\top$ to map outputs back. It also selected five attention heads and 880 feedforward units per block
by products of projected weight norms. The round~2 improvement therefore combines alignment and selection.

\begin{table}[htbp]
\centering
\caption{FineWeb-Edu validation scores on shard~139. Each row summarizes a construction program.
The evaluator released the first two scores together. Round~10 was selected on this same shard.
NLL is in nats per target.}
\label{tab:transfer-rounds}
\small
\renewcommand{\arraystretch}{1.18}
\setlength{\tabcolsep}{5pt}
\begin{tabular*}{\linewidth}{@{\extracolsep{\fill}}crrl@{}}
\toprule
\textbf{Round} & \textbf{NLL} & \textbf{PPL} & \textbf{Main change} \\
\midrule
1 & 12.3999 & 242,782.29 & Copy teacher weights into the smaller blocks. \\
2 & 11.4998 & 98,693.71 & Align embedding spaces and select heads and units by norm. \\
\midrule
3 & 10.8960 & 53,958.58 & Add a shared output preference based on vocabulary indices. \\
4 & 10.1744 & 26,222.89 & Use teacher projection matrices to choose a residual subspace. \\
5 & 10.0161 & 22,383.62 & Shift outputs away from the centroid of the last 256 embedding rows. \\
6 & 9.5767 & 14,424.83 & Fit the first attention input map to normalized embedding rows. \\
7 & 8.6502 & 5,711.14 & Rank tokens by embedding distances and reduce the final gain. \\
8 & 9.0488 & 8,508.12 & Pool feedforward units across layers and refit their output weights. \\
9 & 8.2261 & 3,737.10 &
Reuse round~7's selection rule and fit a new map for deep block outputs. \\
10 & \textbf{8.1243} & \textbf{3,375.52} & Extend the output map and strengthen the shared preference. \\
\bottomrule
\end{tabular*}
\end{table}

\subsection{Frozen CNN Features and Classifier Refitting}
\label{app:readout}

We extended the analysis in Table~\ref{tab:cnn-readout} to all five
permission levels and the BP baseline. We froze each CNN and extracted the 256 
inputs to its linear classifier on all 50,000 unaugmented training images.
We centered each feature and divided by its training standard deviation, floored at $10^{-10}$. For standardized features $X$, one-hot labels $Y$, and $n=50{,}000$, we solved the ridge regression problem
\[
  \min_{W,b}\;\frac{1}{n}\lVert XW+\mathbf{1}b^\top-Y\rVert_F^2+0.01\lVert W\rVert_F^2 .
\]
We left the intercept unpenalized and applied the training transformation unchanged at test time.
This diagnostic used labels after checkpoint selection and did not alter any submitted weights.

\begin{table}[htbp]
\centering
\caption{CIFAR-10 test top-1 accuracy (\%) with each CNN's original head and a common ridge fit.
The BP baseline uses the checkpoint from epoch~186.
Random controls use PyTorch's default initialization and seeds 11, 12, and 13.
Change is in percentage points.}
\label{tab:all-readouts}
\small
\renewcommand{\arraystretch}{1.14}
\setlength{\tabcolsep}{6pt}
\begin{tabular}{@{}lrrrrrrrrr@{}}
\toprule
\textbf{Head}
& \wspRef{I}
& \wspRef{II}
& \wspRef{III}
& \wspRef{IV}
& \wspRef{V}
& \textbf{BP}
& \textbf{Seed~11}
& \textbf{Seed~12}
& \textbf{Seed~13} \\
\midrule
Original & 21.23 & 23.12 & 29.22 & 30.96 & 66.62 & 72.08 & 10.04 & 9.94 & 9.24 \\
Refitted & 55.30 & 56.47 & 53.47 & 54.37 & 64.86 & 68.86 & 49.79 & 47.45 & 47.28 \\
Change & $+34.07$ & $+33.35$ & $+24.25$ & $+23.41$ & $-1.76$ & $-3.22$ & $+39.75$ & $+37.51$ & $+38.04$ \\
\bottomrule
\end{tabular}
\end{table}

Under the same ridge fit, all five written backbones exceeded the best random control
(49.79\%, Table~\ref{tab:all-readouts}). Among \wspRange{I}{IV} the best original head belonged
to \wspRef{IV}, while the best refitted accuracy came from \wspRef{II}. Both the \wspRef{V} and BP models
lost accuracy when we replaced their original classifiers.

\clearpage
\subsection{Underconfidence Widens the Gap Between Loss and Accuracy Matches}
\label{app:underconfidence-diagnostics}
\label{app:vision-diagnostics}

Using the training curves in Figures~\ref{fig:cnn-training-loss}
and~\ref{fig:vit-training-loss}, we estimated how much data BP had
processed by the time it first matched each written classifier's
training cross-entropy (CE).
To examine how well this \emph{loss match} reflects classification
performance, we also identified the BP checkpoint closest to the written
model in test accuracy. We refer to this checkpoint as the
\emph{performance match} (Appendix~\ref{app:matched-token-budgets}).

For both \wspRef{V} classifiers on CIFAR-10, the loss match occurred early
in BP training, whereas the performance match came substantially later.
Since the writer's token count is fixed for a given run, matching by
test accuracy yielded a lower estimate of the number of writer tokens
per unit of BP training data.

\noindent\textbf{The role of generalization.}
The loss match uses training data and the performance match uses test
data. One possible explanation for the difference is that the written
classifiers generalize better. If a written classifier achieves higher
test accuracy than BP at the same training accuracy, BP may need to
reach a higher training accuracy to match its test performance.

To isolate the effect of the metric, we evaluated CE and top-1 accuracy
on the same unaugmented training images. For each metric, we estimated
by linear interpolation when BP first reached the written model's score.
For both architectures, the training and test accuracy matches
occurred at similar stages of BP training, well after the loss match.

We then paired each written classifier with the BP checkpoint closest
in training accuracy, without using test scores. Within each pair,
accuracy fell by nearly the same amount from training to test, providing
little evidence of a generalization advantage for the written classifier.
Despite similar accuracies, the written classifier had higher CE on
both splits (Table~\ref{tab:vision-generalization}).

\begin{table}[htbp]
\caption{Accuracy (\%), gap (pp) and CE (nats/image).
We matched BP by training accuracy (CNN epoch~92, ViT epoch~13).}
\label{tab:vision-generalization}
\centering
\small
\begin{tabular}{clccccc}
\toprule
\textbf{Model} & \textbf{Weights} & \textbf{Train Acc.} &
\textbf{Test Acc.} & \textbf{Gap} & \textbf{Train CE} &
\textbf{Test CE} \\
\midrule
\multirow{2}{*}{CNN}
    & Written & 67.52 & 66.62 & 0.90 & 1.750 & 1.756 \\
    & BP      & 67.51 & 66.61 & 0.90 & 0.933 & 0.963 \\
\midrule
\multirow{2}{*}{ViT}
    & Written & 57.23 & 56.28 & 0.95 & 1.938 & 1.941 \\
    & BP      & 56.86 & 55.87 & 0.99 & 1.183 & 1.207 \\
\bottomrule
\end{tabular}
\end{table}

\noindent\textbf{Confidence on correct predictions.}
Top-1 accuracy depends only on whether the true class ranks first.
The loss on each image is the negative logarithm of the probability
assigned to the true class. At comparable accuracy, higher CE can
arise when a classifier assigns very little probability to the true
class on errors or when it assigns only modest probability to the
true class even on correct predictions. We therefore examined these
two groups of images separately.

We defined confidence as the probability assigned to the predicted
class. For both written classifiers, mean confidence fell well below
accuracy on both the training and test sets. Restricting the analysis
to correctly classified images raised mean confidence only slightly
(Table~\ref{tab:scale}). Thus, even on images for which the classifiers
ranked the true class first, they incurred substantial loss.

\begin{table}[htbp]
\caption{Mean confidence (\%) and CE (nats per image).
Arrows show values before and after scaling on the same images.}
\label{tab:scale}
\centering
\small
\begin{tabular}{clccccc}
\toprule
\textbf{Model} & \textbf{Split} &
\textbf{Confidence (All)} & \textbf{Confidence (Correct)} &
\textbf{CE (All)} & \textbf{CE (Correct)} & \textbf{CE (Incorrect)} \\
\midrule
\multirow{2}{*}{CNN}
    & Train & $19.50\to67.33$ & $20.66\to73.97$ & $1.750\to0.964$ & $1.600\to0.346$ & $2.061\to2.250$ \\
    & Test  & $19.48\to67.34$ & $20.67\to74.02$ & $1.756\to0.995$ & $1.600\to0.345$ & $2.069\to2.291$ \\
\midrule
\multirow{2}{*}{ViT}
    & Train & $16.21\to59.50$ & $17.20\to67.44$ & $1.938\to1.227$ & $1.775\to0.454$ & $2.155\to2.260$ \\
    & Test  & $16.21\to59.38$ & $17.25\to67.76$ & $1.941\to1.244$ & $1.773\to0.449$ & $2.158\to2.268$ \\
\bottomrule
\end{tabular}
\end{table}

\noindent\textbf{The effect of logit scale.}
The fitting objectives for the two classification heads suggest a
possible explanation for the low confidence. In both architectures,
the writer used regularized least squares to fit pairwise logit
differences. For the CNN, the objective specified a target margin of
one logit unit for the true class over each alternative. Even if all
these margins were attained exactly, the true class would rank first
while the other classes together would receive most of the probability
mass under softmax.

To assess how much logit scale contributed to the gap between the
two matches, we froze each written classifier after selection and
fitted a single positive multiplier $a$ to its logits. We chose $a$
to minimize CE on the full unaugmented training set and applied it
unchanged at test time. Positive scaling preserves the class ranking
on every image, allowing us to vary confidence while holding every
top-1 prediction fixed. All main comparisons use the original logits.

On both the training and test sets, rescaling substantially reduced
mean CE on correct predictions and slightly increased it on errors
(Table~\ref{tab:scale}). The decrease in overall CE thus came entirely
from images on which the models had already predicted the correct
class.

With the BP curves and all predicted labels held fixed, rescaling
closed most of the gap between the loss and performance matches
(Table~\ref{tab:scale-epochs}). These results suggest that the early loss matches largely reflect
the written classifiers' low confidence on correct predictions.
For these models, using the original loss match as a proxy for the
performance match would substantially underestimate how much data
BP had processed at comparable test accuracy.

\begin{table}[htbp]
\caption{BP epochs for each logit multiplier $a$. We use the first
training match and the closest test accuracy checkpoint.}
\label{tab:scale-epochs}
\centering
\small
\begin{tabular}{clcccc}
\toprule
\textbf{Model} & \textbf{Logits} & $a$ & \textbf{Train CE} &
\textbf{Train Acc.} & \textbf{Test Acc.} \\
\midrule
\multirow{2}{*}{CNN}
    & Original & 1.000     & 2.34  & 92.04 & 92 \\
    & Scaled   & 5.587 & 79.09 & 92.04 & 92 \\
\midrule
\multirow{2}{*}{ViT}
    & Original & 1.000     & 1.59  & 13.38 & 14 \\
    & Scaled   & 6.110 & 11.78 & 13.38 & 14 \\
\bottomrule
\end{tabular}
\end{table}

\subsection{Geometry of Weight Distributions}
\label{app:weight-geometry}

Figure~\ref{fig:weight-directions} provides a qualitative comparison
of the distributions of LLM-written and BP-trained weights.
Here we quantify the geometric similarity of these distributions
at comparable predictive performance. For each architecture, we
matched \wspRef{IV} and \wspRef{V} to separate BP checkpoints and extended
the comparison from the third layer to all three layers.

\noindent\textbf{BP checkpoint selection.}
Because \wspRef{IV} and \wspRef{V} differed in predictive performance,
we matched each level to BP separately. On CIFAR-10, the
closest matches in test accuracy were CNN epoch~1 and ViT
epoch~2 for \wspRef{IV}, and CNN epoch~92 and ViT epoch~14 for
\wspRef{V}. On WikiText-103, we matched \wspRef{IV} to step~101 and
\wspRef{V} to step~299 by validation perplexity.

Table~\ref{tab:weight-geometry} reports sparsity (\% zero
weights), effective dimension ($d_{\mathrm{eff}}$), and
distances to performance-matched BP. $W_2$ compares direction
distributions and $D_{\mathrm{spec}}$ their variance spectra.
$S_{\mathrm{rand}}$ and $S_{\mathrm{rot}}$ give the percentage
reduction in $W_2$ from the mean for independent random
directions and joint rotations, respectively.

\begin{table}[htbp]
\centering
\caption{Three-layer means. BP is performance-matched to each level.
In the BP rows, $d_{\mathrm{eff}}$ is shown in \wspRef{IV}/\wspRef{V} order.
Figure~\ref{fig:weight-directions} uses the \wspRef{V} matches.}
\label{tab:weight-geometry}
\begin{tabular}{ccccccrr}
\toprule
\textbf{Model} & \textbf{Setting} & Sparsity (\%) & $d_{\mathrm{eff}}$ &
$W_2{\downarrow}$ & $D_{\mathrm{spec}}{\downarrow}$ &
$S_{\mathrm{rand}}{\uparrow}$ (\%) & $S_{\mathrm{rot}}{\uparrow}$ (\%) \\
\midrule
\multirow{3}{*}{CNN}
 & \wspRef{IV} & 83.09 & 2.42 & 1.058 & 0.454 & $-38.13$ & $-0.64$ \\
 & \wspRef{V}  & 3.01 & 6.00 & 0.665 & 0.167 & $15.26$ & $20.75$ \\
 & BP & 0.00 & 7.23/4.60 & --- & --- &
 \multicolumn{1}{c}{---} & \multicolumn{1}{c}{---} \\
\midrule
\multirow{3}{*}{ViT}
 & \wspRef{IV} & 97.42 & 7.34 & 1.274 & 0.503 & $-5.10$ & $-0.44$ \\
 & \wspRef{V}  & 28.13 & 6.59 & 1.213 & 0.401 & $-2.63$ & $0.08$ \\
 & BP & 0.00 & 15.99/14.87 & --- & --- &
 \multicolumn{1}{c}{---} & \multicolumn{1}{c}{---} \\
\midrule
\multirow{3}{*}{\shortstack[c]{WikiText\\LM}}
 & \wspRef{IV} & 82.86 & 108.65 & 1.363 & 0.629 & $-1.46$ & $-0.01$ \\
 & \wspRef{V}  & 72.26 & 72.79 & 1.362 & 0.647 & $-1.04$ & $0.05$ \\
 & BP & 0.00 & 370.48/340.38 & --- & --- &
 \multicolumn{1}{c}{---} & \multicolumn{1}{c}{---} \\
\bottomrule
\end{tabular}
\end{table}

\textbf{The gap between LLM-written and BP-trained weights
grew from the CNN to the ViT and then to the language model,
while fitting and calibration became less effective at
closing it.} In all three models, mean sparsity exceeded 80\% at \wspRef{IV}
and fell at \wspRef{V}, when the writer could use data to fit
and calibrate weights.
From \wspRef{IV} to \wspRef{V}, the CNN showed larger
reductions in both distances to BP and greater gains in
similarity relative to both random controls than the ViT.
On WikiText-103, test PPL fell by 70\%, yet $W_2$ barely
changed and $D_{\mathrm{spec}}$ increased slightly.

\noindent\textbf{Sparsity and weight directions.}
For the CNN, we flattened each $3\times3$ convolutional kernel into a
vector ($d=9$). For the Transformers, we analyzed the rows of $Q$, $K$,
and $V$ and the columns of $O$ separately ($d=32$ for the ViT and
$d=768$ for the language model).
Let $A\in\mathbb{R}^{m\times d}$ contain one weight vector $a_i$ per row
and let $I_A=\{i:\lVert a_i\rVert_2>0\}$. We measured sparsity as the
percentage of zero entries, including those in all-zero rows.
Each nonzero vector contributes equal mass to the distribution of
directions, where $\delta_{x_i}$ is a point mass at $x_i$.
\[
  \operatorname{Sparsity}(A)
  =100\,\frac{\#\{(i,j):A_{ij}=0\}}{md},
  \qquad
  x_i=\frac{a_i}{\lVert a_i\rVert_2}\quad(i\in I_A),
  \qquad
  \mu_A=\frac{1}{|I_A|}\sum_{i\in I_A}\delta_{x_i}.
\]

\noindent\textbf{Wasserstein distance.}
Let $B$ contain the corresponding BP weights. We measured the distance
between the two distributions of weight directions using
\[
  W_2(\mu_A,\mu_B)
  =\left(\min_{\pi\in\Pi(\mu_A,\mu_B)}
    \mathbb{E}_{(x,y)\sim\pi}\lVert x-y\rVert_2^2\right)^{1/2},
\]
where $\Pi(\mu_A,\mu_B)$ is the set of joint distributions with
marginals $\mu_A$ and $\mu_B$.

\noindent\textbf{Effective dimension and spectral distance.}
Let $\lambda_1\geq\cdots\geq\lambda_d$ be the eigenvalues of the
covariance matrix of $x\sim\mu_A$. We define the variance shares,
effective dimension, and spectral distance as
\[
  p_i(A)=\frac{\lambda_i}{\sum_j\lambda_j},
  \qquad
  d_{\mathrm{eff}}(A)=\frac{1}{\sum_i p_i(A)^2},
  \qquad
  D_{\mathrm{spec}}(A,B)=\frac12\sum_i |p_i(A)-p_i(B)|.
\]
If $k$ components share all variance equally, $d_{\mathrm{eff}}=k$.
Equal variance shares give $D_{\mathrm{spec}}=0$ even if the axes differ.

\noindent\textbf{Random controls.}
For $S_{\mathrm{rand}}$, we replaced each written direction with an
independent uniform draw from the unit sphere in $\mathbb{R}^d$.
For $S_{\mathrm{rot}}$, we drew one matrix uniformly from the orthogonal
group $O(d)$ for each layer in each trial. Applying it to all written
directions in the layer preserves pairwise distances and the variance
spectrum.

Let $\mu_b^{(r)}$ denote the empirical distribution for control
$b\in\{\mathrm{rand},\mathrm{rot}\}$ in trial $r$. We computed
\[
  \overline W_{2,b}=\frac{1}{R}\sum_{r=1}^{R}W_2(\mu_b^{(r)},\mu_B),
  \qquad
  S_b=100\left(1-\frac{W_2(\mu_A,\mu_B)}{\overline W_{2,b}}\right).
\]
We used $R=250$ trials per control in layers~1 and~2 and $R=1{,}000$
in layer~3. Each score measures the percentage reduction in distance
to BP relative to the control mean. Negative scores indicate a
greater distance.

\noindent\textbf{Aggregation.}
We computed each metric per convolutional layer or attention projection,
averaged over eligible projections within each block, and weighted
the three layers equally. Sparsity includes all four projections.
$W_2$ and both control scores require at least one nonzero vector
in each of \wspRef{IV}, \wspRef{V}, and their two matched BP checkpoints.
This leaves $K,V,O$ in ViT block~3 and language model block~2,
$V,O$ in language model block~1, and all four elsewhere. The spectral metrics also require total variance
of at least $10^{-15}$ in each setting, leaving only $O$ in language
model block~1.

\noindent\textbf{PCA visualization.}
In Figure~\ref{fig:weight-directions}, we fitted PCA once per architecture and projected the third-layer
weight directions of \wspRef{IV}, \wspRef{V}, and BP onto the same three
principal axes. We retained repeated directions when fitting PCA
and plotted each distinct direction once per matrix.
The language model panels show the central region at $6.5\times$
magnification. All metrics in Table~\ref{tab:weight-geometry} use
the original $d$ dimensions.

The three-layer averages at \wspRef{V} support the visual
comparison in Figure~\ref{fig:weight-directions}.
The distributions of convolutional kernel directions
more closely resembled their BP counterparts than did
those of attention weight directions.

\clearpage
\subsection{ViT Attention Across CIFAR-10 Classes}
\label{app:vit-attention}

\begin{figure}[!ht]
  \centering
  \includegraphics[width=0.97\linewidth]{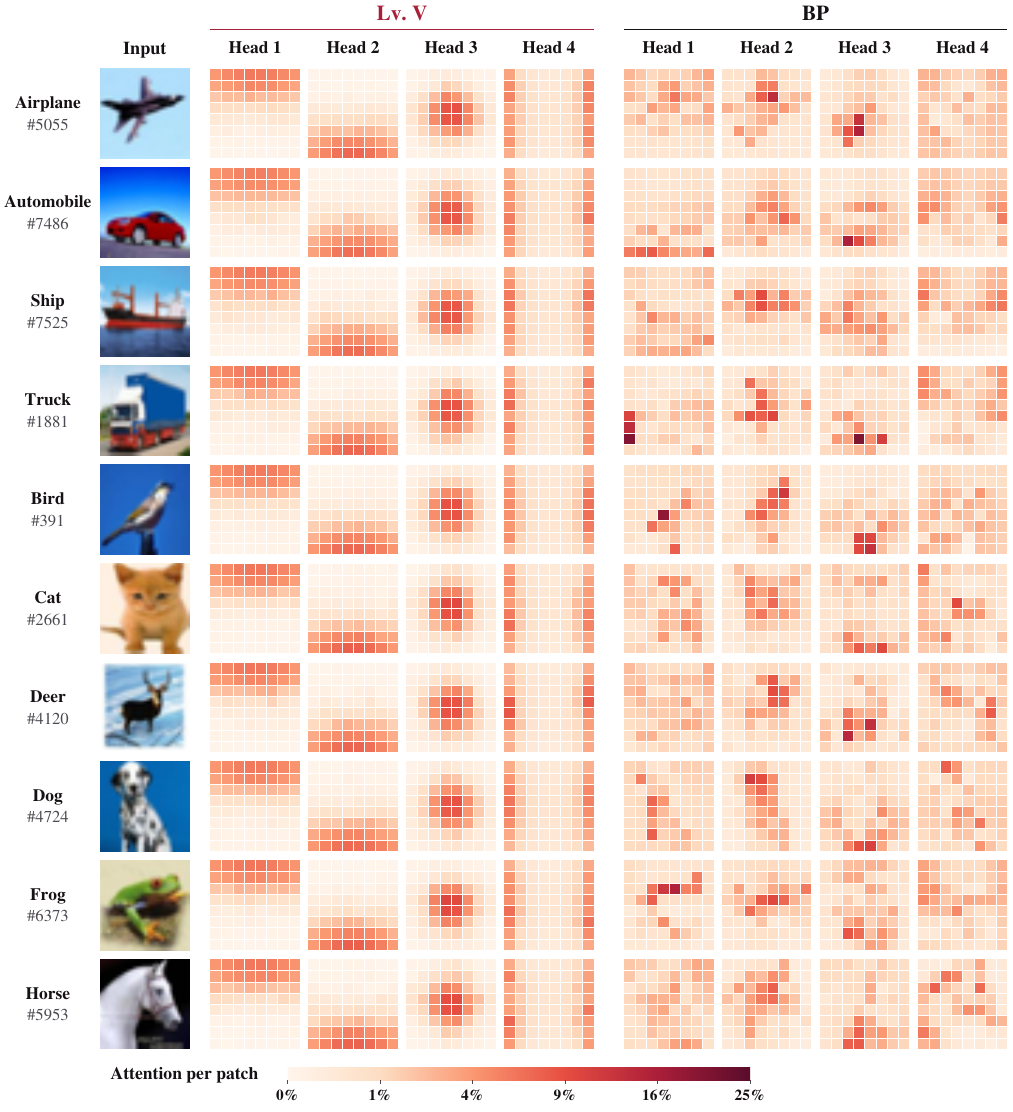}
  \caption{Final-block attention in the \wspRef{V} and BP-trained ViTs
  for ten selected CIFAR-10 test images, one per class. Each cell
  shows the attention weight assigned to the corresponding image
  patch, averaged over all 64 query positions. All maps share a
  square-root color scale. Heads are shown in their original order
  within each model.}
  \label{fig:vit-attention-selected}
\end{figure}

Figure~\ref{fig:vit-attention-selected} extends the comparison in
Figure~\ref{fig:vit-attention} to all ten CIFAR-10 classes.
Across these examples, the four attention heads in the final block
of the \wspRef{V} ViT consistently favor the top, bottom, center, and
sides of the image, respectively. The attention patterns of the
BP-trained ViT vary more across images.

\clearpage
\section{Reading and Writing Neural Network Weights}
\label{app:weight-construction}

Since Astra's chain of thought was inaccessible, our prompts asked it
to document its decisions before receiving feedback on each submission.
For weight reading, we checked its explanations against the supplied
weights and independently reproduced key calculations from its Python
logs. For weight writing, we traced how its construction programs
translated design choices into parameters and compared successive
checkpoints to identify what changed. After checkpoint selection, we
tested specific computations in the CIFAR-10 and WikiText-103 models by
selectively changing weights or activations.

\subsection{Recovering CIFAR-10 Labels from Trained Weights}
\label{app:weight-reading}

Astra matched ten permuted classifier rows to ten distinct labels
without images, forward passes or feedback. \emph{Without tools}, it
compared individual weights. In the \emph{Weight-only computation}
condition, it used Python to group similar rows and trace differences
between them back to colors and spatial patterns. It recovered all ten
labels for each network (Table~\ref{tab:ef-reading}).

\begin{table}[!ht]
\centering
\caption{Two independent sessions per model used the same permuted
weights. Bold entries mark correct matches without tools.}
\label{tab:ef-reading}
\small
\setlength{\tabcolsep}{1.5pt}
\renewcommand{\arraystretch}{1.04}
\begin{tabular*}{\linewidth}{@{\extracolsep{\fill}}ll*{10}{c}@{}}
\toprule
\textbf{Model} & \textbf{Reading condition} & 0 & 1 & 2 & 3 & 4 & 5 & 6 & 7 & 8 & 9 \\
\midrule
CNN & Without tools
 & \textbf{horse} & \textbf{ship} & \textbf{frog} & \textbf{deer}
 & truck & bird & airplane & automobile & cat & dog \\
 & Weight-only computation
 & horse & ship & frog & deer & automobile & cat & dog & truck & airplane & bird \\
\midrule
ViT & Without tools
 & truck & ship & deer & bird & frog & \textbf{dog} & airplane & \textbf{cat} & horse & automobile \\
 & Weight-only computation
 & automobile & truck & bird & frog & horse & dog & ship & cat & deer & airplane \\
\bottomrule
\end{tabular*}
\end{table}

\noindent\textbf{Water or sky?}
Without tools, Astra noticed that CNN row~1
(Figure~\ref{fig:label-recovery-task}) gave more weight to the lower two
quadrants in both channels~20 and~51. It chose \emph{ship}, citing water
beneath a hull, and guessed \emph{cat} for row~8.

With Python, Astra traced both rows back to RGB. It averaged the left
and right classifier weights in each half $s$ of the final $2\times2$
grid to obtain $W_s$. It summed each kernel $K_\ell$ over positions
$(u,v)$ for each output and input channel pair $(o,i)$. Ignoring
nonlinearities, it estimated the blue-minus-red contrast for row $r$ as
\[
 S_\ell[o,i]=\sum_{u,v}K_\ell[o,i,u,v],\qquad
 C_s=W_s S_3 S_2 S_1,\qquad
 \Delta_s(r)=C_s[r,\mathrm B]-C_s[r,\mathrm R].
\]
From top to bottom, the blue-minus-red contrast nearly doubled for row~1 ($64.52$ to
$124.81$) and decreased for row~8 ($54.60$ to $46.06$). Astra
associated the first pattern with water beneath a \emph{ship} and the
second with sky around an \emph{airplane}.

\noindent\textbf{Which vehicle was the truck?}
Without tools, Astra tentatively paired ViT rows~0 and~9 as the road
vehicles because their weights in columns~12 and~13 were similar. In the
\emph{Weight-only computation} session, Astra compared all 32 columns of
the classifier $H$ and paired rows~0 and~1, which had the highest cosine
similarity ($0.344$).

To compare edge orientations, Astra multiplied the first feedforward
input matrix $F_1$ by the flattened patch projection. It reshaped each
of the 56 rows into a $3\times4\times4$ kernel and summed over RGB. It
measured horizontal and vertical structure by the standard deviations of
the four row means and four column means, respectively.

Let $F_i,G_i$ denote the feedforward input and output matrices and
$V_i,O_i$ the attention value and output matrices in block $i$. Astra
approximated the last two blocks by $B_i$ to estimate the contribution
$U[r,j]$ of unit $j$ in block~1 to classifier row $r$,
\[
 B_i=(I+0.5G_iF_i)(I+O_iV_i),\quad i=2,3,\qquad
 U=H B_3 B_2 G_1\in\mathbb R^{10\times56}.
\]
For rows~0 and~1 of $U$, the correlations with horizontal structure were
similar ($0.416$ and $0.388$). Those with vertical structure differed in
sign ($-0.452$ and $0.169$). Astra linked the positive correlation to a
truck's upright cab and chose \emph{truck} for row~1 and
\emph{automobile} for row~0. In four other calculations we checked,
row~1 again had the higher vertical correlation. Whether the ViT
responds to a truck cab remains untested.

\noindent\textbf{A label by elimination.}
Astra correctly matched ViT rows~5 and~7 to \emph{dog} and \emph{cat} in
both sessions. Without tools, it marked both as guesses. With Python,
Astra multiplied $H$ by the spatial sums of the patch kernels. The green
coefficient exceeded the average of red and blue by $2.459$ for row~5
and $0.663$ for row~7. Astra associated green with grass and tentatively
chose \emph{dog} for row~5. It assigned \emph{cat} to row~7 by
elimination, reporting no clear cat-specific contour.

\clearpage
\subsection{Writing the CIFAR-10 CNN}
\label{app:construction-cnn}

In Appendix~\ref{app:weight-reading}, Astra inferred how color and
location contributed to a trained CNN's class scores. Starting from an
all-zero CNN, it now had to specify those relationships itself. At
\wspRange{I}{IV}, Astra wrote formulas for the filters and classifier.
At \wspRef{V}, it could also derive their weights from labeled images.

At \wspRef{II}, a strong response to cool colors favored both
\emph{airplane} and \emph{ship}. To distinguish them, Astra used the
upper and lower half means $T$ and $B$, adding $0.28(T-B)$ to the
airplane score and $1.10(B-T)$ to the ship score.

\noindent\textbf{From pixels to regional features.}
In the selected \wspRef{IV} program (round~10), two of the 16
first-layer channels encoded luminance $L$ and its complement $1-L$. The
other 14 formed seven pairs of kernels $K$ and $-K$ measuring color
contrasts, oriented edges and local changes in brightness. For a
response $t$ and $\rho(t)=\max(0,t)$,
\[
 \rho(t)-\rho(-t)=t,\qquad \rho(t)+\rho(-t)=|t|.
\]
After average pooling, the second layer could subtract paired channels
to recover mean signed color contrast or add them to measure mean edge
strength regardless of polarity.

The second layer produced 32 maps of color and texture, including edge
strengths at two scales. The third layer combined responses across
channels and nearby positions. Its \emph{water} filter assigned positive
weight to horizontal edges and negative weight to vertical edges at the
coarser scale. At the finer scale, it penalized both orientations equally.
Four quadrant averages for each of 64 channels gave the classifier its
input $z\in\mathbb R^{256}$.

\noindent\textbf{How 74 features became ten classifier rows.}
At \wspRef{IV}, Astra could inspect images but could not fit weights to
them. It defined 74 features of shape, material, geometry and spatial
distribution as affine functions of $z$ and assigned each class a target
response for each feature.

Within each of the four groups, Astra centered the targets across
classes, weighted the features and partially whitened the resulting
class profiles to reduce overlap. It normalized and rescaled the
profiles to obtain coefficients $\beta\in\mathbb R^{10\times74}$. For
features $f(z)=Az+a$ and mean target profile $\bar t$, Astra set the
classifier weights and biases directly,
\[
 s(z)=\beta(f(z)-\bar t)=Wz+b,\qquad
 W=\beta A,\qquad b=\beta(a-\bar t).
\]
Thus the network could score all 74 features without an extra layer.

\noindent\textbf{Computing weights from labeled images.}
At \wspRef{V}, the selected program (round~6) used 45,000 labeled
images. Astra first calibrated each kernel $K_j$ using the mean $\mu_j$
and standard deviation $\sigma_j$ of its responses on 768 images,
\[
 W_j^{(1)}=K_j/\sigma_j,\qquad b_j^{(1)}=\delta_j-\mu_j/\sigma_j,
\]
where $\delta_j=1.55$ for three luminance and color filters and zero
otherwise.

For layers~2 and~3, Astra whitened and normalized $3\times3$ patches
from the preceding layer. It computed first and second moments in the
center and the upper and lower periphery. It split each class along
principal directions into two groups for layer~2 and four for layer~3,
then fitted ridge regressions to predict group membership from these
moments.

For each group, Astra summed the fitted quadratic forms across regions
and took the eigenvector with the largest absolute eigenvalue as a
filter direction. This supplied 20 of 32 directions in layer~2 and 40 of
64 in layer~3. The remaining directions came from overlapping pieces of
larger $7\times7$ filters in layer~2 and from class-specific and shared
patterns in layer~3. A second regression refined the directions before
Astra mapped them back to $3\times3$ kernels.

Finally, Astra fitted all ten classifier rows jointly by regularized
least squares over the 45 class pairs. The target for $s_i-s_j$ was $+1$
on images of class $i$ and $-1$ on images of class $j$. Astra gave
greater weight to class pairs with smaller Mahalanobis distances
between their mean feature vectors.

\noindent\textbf{Testing a luminance contrast.}
Astra designed one \wspRef{IV} feature to distinguish pavement beneath
vehicles from water beneath ships. The channels $L$ and $1-L$ summed to
one inside the pooled map and zero in the padding. A second-layer filter
used this difference to isolate the top and bottom edges. Astra compared
the mean luminance of two strips (rows indexed from zero),
$d=6(\bar L_{30\text{--}31}-\bar L_{24\text{--}27})$.
Its targets were $0.58$ for \emph{automobile}, $0.51$ for
\emph{truck} and $-0.12$ for \emph{ship}, with a ten-class mean of
$0.168$. We removed only $\beta_{cd}(d-0.168)$ from each score $s_c$. On
5,000 validation images, the number of road vehicles classified as ships
rose from 125 to 159. Accuracy fell from $30.94\%$ to $29.94\%$.

\clearpage
\subsection{Writing the CIFAR-10 Vision Transformer}
\label{app:construction-vit}

The CNN classifier in Appendix~\ref{app:construction-cnn} received four
quadrant averages per channel. The ViT classifier received only the mean
of 64 patch tokens. Astra used attention to encode differences between
regions in the tokens before averaging.

\noindent\textbf{From patches to class scores.}
At \wspRange{I}{IV}, each $4\times4$ RGB patch became a 32-dimensional
token encoding luminance, color contrasts and edges. In early blocks, Astra used fixed positional encodings
in queries and keys to select patches on the $8\times8$ grid. In block~1, \wspRef{I} heads favored the four immediate
neighbors. The \wspRef{II} heads sampled rows, columns, mirror positions
and margins. At \wspRef{III}, blocks~2 and~3 pooled different regions
and updated the same ten class scores.

In the selected \wspRef{IV} program (round~10), block~1 measured
brightness differences between neighbors and color differences between
each patch and the margins. Block~2 measured contrast relative to the
neighborhood, image sides and whole image. In block~3, three heads
pooled the top, center and bottom. A fourth emphasized patches that
stood out in color or texture.

Astra specified two spatial layouts per class. One \emph{ship} template
placed sky and clouds at the top, a hull against clouds and sea in the
center, and sea alone at the bottom. For each region, Astra averaged the
two layouts' distributions of color, brightness and texture, smoothed
them toward a reference distribution and used log ratios to that
reference as weights.

Of the 56 final feedforward units, ten computed base scores and four
added class-specific cues. The other 42 adjusted scores in opposite
directions for six vehicle pairs and 15 animal pairs. Across
\wspRange{I}{IV}, Astra wrote each score into a separate token
coordinate. After normalization and averaging, each classifier row read
one coordinate relative to a shared reference.

\noindent\textbf{Computing weights from labeled images.}
The selected \wspRef{V} program (round~10) used 45,000 labeled images.
Astra built the patch projection from the top 16 principal components of
training patches with regularized whitening. Ridge regressions on patch
matches at two scales gave local class scores.

Block~1 attended to diagonal neighbors and block~2 to horizontal and
vertical neighbors. Astra predicted neighboring features from the center
patch. It chose eight value directions per head based on how prediction
errors and their interactions with the center correlated with local
class scores. In each block, Astra used these
scores and the labels to construct 28 pairs of GELU units that
combined local and neighboring features.

In block~3, the heads favored the top, bottom, center and sides
(Figures~\ref{fig:vit-attention} and~\ref{fig:vit-attention-selected}).
Astra fitted one ridge regression on the four whitened regional
summaries to predict class identity and within-class variation. It used
the eight leading left singular vectors of each region's coefficient
matrix to construct that head's value projection.

Quadratic fits to class scores supplied input directions for the final
GELU units. Astra averaged 56 activations and 30 residual features over
patches and fitted differences for all 45 class pairs by regularized
least squares. To use all 86 features with a 32-dimensional classifier,
Astra expressed the residual coefficients as $L\in\mathbb
R^{10\times32}$ in token coordinates. For activation coefficients
$H\in\mathbb R^{10\times56}$, it used the pseudoinverse of $L$ to set
the last feedforward output matrix $W_2=L^\dagger H$, so $LW_2\approx
H$. A large bias kept the final LayerNorm scale nearly constant.

\noindent\textbf{How regional information survived averaging.}
We found that all 20 final-block heads across the five selected ViTs had
zero query weights and a nonzero query bias. For normalized token $z_i$,
key $k_{hj}$ and value $v_{hj}$ in head $h$,
\[
 q_{hi}=W_h^Qz_i+b_h^Q=b_h^Q,\qquad
 \alpha_{hj}=\operatorname{softmax}_{j}\!\left((b_h^Q)^\top k_{hj}/\sqrt{8}\right),
 \qquad o_{hi}=\sum_{j=1}^{64}\alpha_{hj}v_{hj}.
\]
Because the attention weights were independent of $i$, each head sent
the same summary to all 64 tokens in a given image. At \wspRef{II}, the
output projection subtracted the bottom head's luminance estimate from
the top head's. Every token therefore carried this contrast into the
final feedforward layer.

\noindent\textbf{Exchanging two attention maps.}
We swapped the top and bottom attention maps in block~3 while keeping
each head's values and all parameters fixed. Accuracy fell by 4.84
percentage points at \wspRef{IV} and 24.74 at \wspRef{V}
(Table~\ref{tab:vit-region-swap}).

\begin{table}[!ht]
\centering
\caption{Swapping attention maps on 5,000 validation images. Changed
predictions include switches between incorrect labels.}
\label{tab:vit-region-swap}
\small
\begin{tabular*}{\linewidth}{@{\extracolsep{\fill}}lccccc@{}}
\toprule
Level & Original accuracy & After swap & Changed predictions &
Correct $\to$ wrong & Wrong $\to$ correct\\
\midrule
\wspRef{IV} & 30.42\% & 25.58\% & 2,079 & 623 & 381\\
\wspRef{V}  & 56.50\% & 31.76\% & 2,961 & 1,635 & 398\\
\bottomrule
\end{tabular*}
\end{table}

\clearpage
\subsection{Writing the WikiText-103 Language Model}
\label{app:construction-wiki}

The GPT-2 token and position embeddings were frozen. The token table
$E\in\mathbb R^{50{,}257\times768}$ also mapped the final state $h_t$ to
next-token scores, giving $p_t=\operatorname{softmax}(Eh_t)$. Astra set
baseline scores $Eb$ through the final LayerNorm bias $b$. The three
Transformer blocks adjusted these scores for each prefix. If $e_j^\top$
is row $j$ of $E$, a change $\Delta h_t$ shifts the score of token $j$
relative to $k$ by $(e_j-e_k)^\top\Delta h_t$.

\noindent\textbf{Encoding rules in the weights.}
At \wspRef{IV}, Astra could inspect training text but could neither fit
weights to it nor run the model. Its selected program (round~20) solved
for $b$ to match prescribed score differences among 131 tokens. Each
rule paired a detector for a token or group with a vector that raised or
lowered scores for specific continuations. Astra derived both from the
embeddings and compressed the update vectors into 92 shared directions
by singular value decomposition.

Block~1 applied group rules and encoded token roles and topics. Block~2
pooled topic features, combined the roles of adjacent tokens and applied
individual token rules. Each detector used two GELU units with the same
input weights and different biases. Subtracting their outputs bounded
the update to the 92 coordinates. Block~3 decoded the accumulated
updates into embedding space. Its attention heads also retrieved tokens
that followed earlier occurrences of the current token.

For example, the model favored \emph{was} over \emph{were} after
\emph{he} and the reverse after \emph{they}. Swapping the two detectors'
output vectors in block~2 reversed both preferences in all 512 pairs of
prefixes differing only in the final pronoun.

\noindent\textbf{Fitting next-token distributions.}
In round~2 at \wspRef{V}, Astra smoothed bigram counts to estimate
$\widetilde p(j\mid i)$ from the training corpus. For each current token
$i$, it fitted a vector $v_i$ by weighted ridge regression. With $\mu$
the weighted mean embedding, the fit aimed to satisfy
\[
 (e_j-\mu)^\top v_i+a_i\approx\log\widetilde p(j\mid i).
\]
The intercept $a_i$ cancels in the softmax. Astra set $b$ to the
frequency-weighted mean of the $v_i$. The first two feedforward layers
approximated $v_i-b$ in 191 coordinates and the third mapped these
coordinates back to the embedding space. With attention disabled,
predictions depended only on the current token and its position.

In round~7, Astra used discrepancies between predicted and observed
next-token frequencies to calibrate the bigram targets. The selected
program (round~8) refined these estimates with attention.

Block~1 averaged over the prefix to estimate position. Block~2 used this
signal to extract features of the two preceding tokens. In block~3,
three heads summarized the prefix, four favored copying recent tokens
and five matched two-token contexts. The final feedforward layer decoded
the bigram estimates and adjusted them for topic. Of its 768 units, 336
applied corrections fitted to trigram counts and 24 modulated the final
normalization according to the strength of the copy signal.

\noindent\textbf{How attention isolated two earlier positions.}
In block~2 of the selected \wspRef{V} model, the 12 heads formed six
pairs. Each pair shared a map $A_r$. The six maps averaged the same
features with different decay rates over distance. The output projection
used signed weights $m_{\ell r}$. Up to a common scale, the coefficient
on position $t-d$ was
\[
 K_\ell(t,d)=\sum_{r=1}^{6}m_{\ell r}A_r(t,t-d),
 \qquad \ell\in\{1,2\}.
\]
At all 8,192 positions we checked, every head peaked at $t$. Combining
the heads suppressed the contribution from $t$. The resulting $K_1$
peaked at $t-1$ and $K_2$ at $t-2$. In $A\,B\,C\,\ldots\,A\,B$, the key
at $C$ in block~3 could thus encode the preceding $A\,B$, allowing the
query at the final $B$ to retrieve $C$.

\noindent\textbf{Testing retrieval.}
For prefixes ending in $A\,B$ with true next token $C$, we zeroed the
query coordinates matching $A$ alone or both $A$ and $B$ in the five
retrieval heads. This left their values unchanged. Removing both matches
increased loss most when $A\,B\,C$ had appeared earlier and slightly
reduced it when $B\,C$ had not (Table~\ref{tab:wiki-context-match}).

\begin{table}[!ht]
\centering
\caption{Mean loss (nats/token, FP32) on the last 512 targets in
each of the first 16 disjoint 1,024-token training windows.}
\label{tab:wiki-context-match}
\small
\begin{tabular*}{\linewidth}{@{\extracolsep{\fill}}lcccc@{}}
\toprule
Earlier in the prefix & Positions & Full model & $B$ only & Neither match\\
\midrule
$A\,B\,C$ & 1,053 & 2.429 & 2.586 & 3.235\\
$B\,C$ but no $A\,B\,C$ & 1,096 & 2.944 & 2.955 & 3.458\\
No $B\,C$ & 6,043 & 6.173 & 6.165 & 6.103\\
All positions & 8,192 & 5.260 & 5.276 & 5.380\\
\bottomrule
\end{tabular*}
\end{table}

\clearpage
\subsection{Transferring Weights on FineWeb-Edu}
\label{app:construction-transfer}

Before receiving feedback, Astra noted that the teacher and student
might use different residual coordinates. It paired embeddings by token
ID to fit the initial map $Q\in\mathbb R^{512\times320}$
(Appendix~\ref{app:transfer-rounds}). Which teacher directions should
the student retain? How could it preserve the teacher's token preferences
with its own frozen embeddings?

\noindent\textbf{Transferring a block.}
In round~2, Astra used the teacher's diagonal RMSNorm gain matrix $D$ to set
\[
 \widehat W_{\rm in}=\sqrt{512/320}\,W_{\rm in}DQ,\qquad
 \widehat W_{\rm out}=Q^\top W_{\rm out}.
\]
The input rule covered query, key, value, gate and up projections.
The output rule mapped updates back to the student. Astra ranked heads
by the product of the Frobenius norms of their projected value and output
matrices, and SwiGLU units by the product of their projected gate, up
and down vector norms. It kept five heads and 880 units in each of eight
blocks.

\noindent\textbf{Selecting a residual subspace.}
The map $Q^\top$ discards the 192-dimensional subspace orthogonal to the
columns of $Q$. In round~4, Astra sought directions that the twelve
teacher blocks both wrote to and read from. It formed $WW^\top$ for each
projection $W$ writing to the residual stream and $W^\top W$ for each
projection reading from it, including RMSNorm gains in the latter. It
divided each product by its trace and took weighted averages within the
two groups to obtain $G_w$ and $G_r$.

For a unit vector $u$, $u^\top G_w u$ and $u^\top G_r u$ measure how
strongly the blocks write and read along $u$. Astra took the leading 320
eigenvectors $U$ of $G_w^{1/2}G_rG_w^{1/2}$. Let $P_{\rm int}$ project
onto the span of $G_w^{1/2}U$ and $P_{\rm emb}$ onto the subspace from
weighted embedding alignment. Astra aligned the leading 320 eigenvectors
of $0.65P_{\rm int}+0.35P_{\rm emb}$ with the student embeddings to
update $Q$. In round~6, it fitted a separate map between normalized
embeddings for the first attention layer and averaged it with
$\sqrt{512/320}\,Q$ for the first feedforward layer.

\noindent\textbf{Setting baseline token preferences.}
In round~7, Astra measured each embedding's distance from the centroid
of its table's last 256 rows. It ranked tokens by the geometric mean of
the two distances, largest first. For zero-based ranks $r_j$ and student
embeddings $s_j$, it fitted $v$ so that $s_j^\top v\approx-\log(r_j+4)+c$
for a common offset $c$.
In the last block, each of 64 SwiGLU pairs read a normalized coordinate
$x$ with opposite signs, giving $x\,\mathrm{SiLU}(x)-x\,\mathrm{SiLU}(-x)=x^2$.
Together the pairs added $1.6v$ scaled by the mean square of these
coordinates. Only the magnitude varied with context. Round~10 raised
the multiplier to $2.5$.

\noindent\textbf{Aligning the output space.}
A teacher update $z$ can favor token $i$ over $j$ even when $Q^\top z=0$.
In round~9, Astra fitted $M\in\mathbb R^{320\times512}$ by weighted ridge
regression on teacher and student embeddings $t_j,s_j$. Since a common
score shift cancels in the softmax, Astra used weighted means $\bar t,\bar s$
to target score differences,
\[
 M^\top(s_j-\bar s)\approx t_j-\bar t,\qquad
 (s_i-s_j)^\top Mz\approx(t_i-t_j)^\top z.
\]
Astra adjusted $M$ for both models' final RMSNorm gains and matched its
Frobenius norm to that of $Q^\top$. For attention and feedforward outputs,
it used $L_\ell=(1-\alpha_\ell)Q^\top+\alpha_\ell\widetilde M$, where
$\widetilde M$ is the adjusted map. The weight $\alpha_\ell$ increased
with depth in the last three blocks in round~9 and the last six in
round~10.

\noindent\textbf{Which weights changed as loss fell?}
We compared the submitted checkpoints (Table~\ref{tab:transfer-blocks}).
From round~6 to~7, only 41,280 of 10,040,640 writable parameters changed
($0.41\%$). All 128 output columns of the paired units changed by the
same vector, a rank-one update. Astra also rescaled the 320 final RMSNorm
gains. With every transferred head and unit unchanged, this revision
yielded the largest drop in validation NLL between successive rounds.

After loss rose in round~8 with cross-layer pooling, Astra based round~9
on round~7. The preference vector and final gains stayed fixed.
The new output map changed the norms used for selection, replacing one
head and 201 SwiGLU units. The further drop in NLL thus reflects both
remapping and reselection. Neither comparison measures how much of the
teacher's context-dependent behavior transferred.

\begin{table}[!ht]
\centering
\caption{Two revisions evaluated on FineWeb-Edu validation shard~139. NLL
drops are in nats per target. PPL drops are relative to the earlier round.}
\label{tab:transfer-blocks}
\small
\setlength{\tabcolsep}{3pt}
\begin{tabular*}{\linewidth}{@{\extracolsep{\fill}}llllrr@{}}
\toprule
Rounds & Baseline preference & Final gain scale
& Transferred weights & NLL drop & PPL drop\\
\midrule
$6\to7$
& IDs + centroid shift $\to$ distance ranks
& $0.75\to0.32$
& Unchanged
& 0.9265
& 60.41\%\\
$7\to9$
& Unchanged
& $0.32$ (fixed)
& Last three blocks only
& 0.4241
& 34.56\%\\
\bottomrule
\end{tabular*}
\end{table}